\documentclass{article} 
\usepackage{iclr2027_conference,times}

\usepackage{amsmath,amsfonts,bm}

\def\eqref#1{equation~\ref{#1}}

\def\1{\bm{1}}

\DeclareMathAlphabet{\mathsfit}{\encodingdefault}{\sfdefault}{m}{sl}
\SetMathAlphabet{\mathsfit}{bold}{\encodingdefault}{\sfdefault}{bx}{n}

\usepackage{hyperref}
\usepackage{url}
\usepackage{amssymb}
\usepackage{booktabs}
\usepackage{multirow}
\usepackage{wrapfig}
\usepackage{subcaption}
\usepackage{graphicx}
\usepackage[table]{xcolor}
\usepackage{makecell}
\usepackage{pifont}

\newcommand{\cmark}{\ding{51}}
\newcommand{\xmark}{\ding{55}}  

\definecolor{softblue}{rgb}{0.2, 0.4, 0.7} 
\hypersetup{
    colorlinks=true,
    citecolor=softblue, 
    linkcolor=softblue, 
    urlcolor=softblue   
}

\usepackage{pifont}   
\newcommand*\circled[1]{\raisebox{.5pt}{\textcircled{\raisebox{-.9pt}{#1}}}}
\newcommand{\accf}[2]{\begin{tabular}[c]{@{}c@{}}#1\\[-2pt]{\scriptsize\textcolor{black!55}{\textbf{#2}}}\end{tabular}}

\newcommand{\std}[1]{{\scriptsize$\pm$#1}}
\newcommand{\metricpair}[4]{\makecell[c]{#1\std{#2}\\[3pt]{\itshape\color{black!55}#3\std{#4}}}}

\newcommand{\baseline}[2]{\makecell[l]{#1\\[1pt]{\color{black!55}(#2)}}}

\title{
\raisebox{-0.4ex}{\includegraphics[height=4ex]{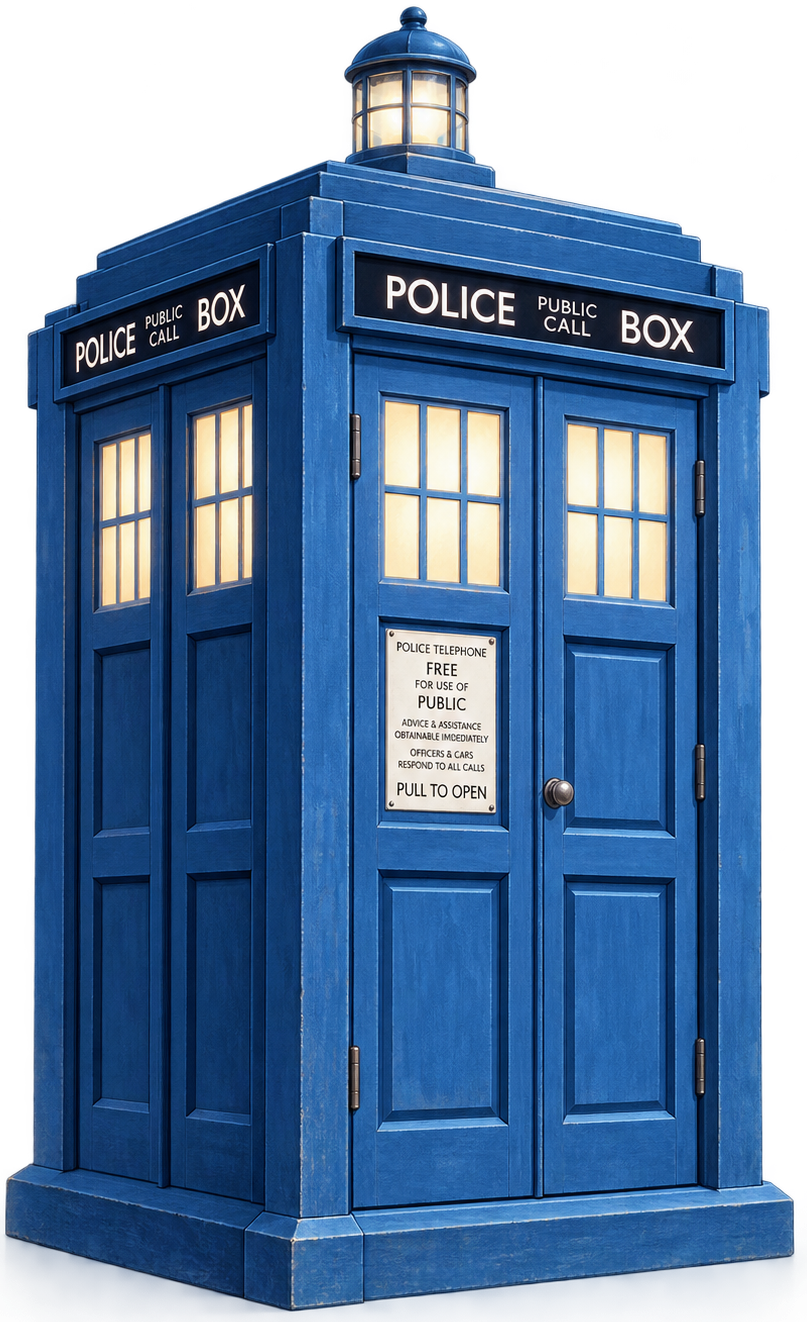}}%
  \hspace{0.1em}
Decoupled in Time, Aligned in Space: \\ Geometric Alignment for Temporally Heterogeneous Federated Continual Learning}

\author{
  Haoyuan Li\textsuperscript{1},
  Zheng Wang\textsuperscript{2},
  Mathias Funk\textsuperscript{1},
  Sen Lin\textsuperscript{2} \&
  Aaqib Saeed\textsuperscript{1} \\
  \textsuperscript{1}Eindhoven University of Technology, The Netherlands \\
  \textsuperscript{2}University of Houston, USA \\
  \texttt{\{h.li,m.funk,a.saeed\}@tue.nl} \\
  \texttt{zwang214@cougarnet.uh.edu, slin50@central.uh.edu}
}

\iclrfinalcopy 
\begin{document}

\maketitle

\begin{abstract}
Federated Continual Learning (FCL) extends federated learning to evolving local data streams, but existing methods largely assume comparable task progression across clients. In realistic edge environments, heterogeneous task workloads cause clients to advance through continual learning at different rates, producing persistent temporal misalignment across learning states. This misalignment biases global aggregation and progressively distorts previously accumulated knowledge. We formalize this problem as \emph{temporal heterogeneity} and propose \textbf{TARDIS} (\textbf{T}emporal-\textbf{A}nchored \textbf{R}epresentation Alignment for \textbf{D}rift-\textbf{I}nhibiting \textbf{S}tabilization). TARDIS progressively constructs a global Equiangular Tight Frame (ETF) as continual knowledge expands, providing shared geometric anchors that maintain representational consistency across heterogeneous client states. Extensive experiments on four continual-learning benchmarks show that TARDIS consistently outperforms representative FCL baselines under both Task-IL and Class-IL settings, with particularly strong gains in global-class prediction and knowledge retention.

\end{abstract}

\section{Introduction}
Centralized machine learning rests on an increasingly fragile premise that data can be assembled into a centralized corpus before optimization begins. Yet the experience from which models must learn is generated overwhelmingly at the network edge, across personal devices, autonomous platforms, sensors, and organizational silos \citep{edge2, edge1}. Federated Learning (FL) responds to this decentralized reality by coordinating distributed clients to optimize a shared model through locally computed updates, while keeping raw data at their sources \citep{konevcny2016federated,fedavg,fedprox}.

The decentralized nature of edge learning extends beyond where data are stored to how they evolve over time. FL addresses the spatial decentralization of data, but typically optimizes over stationary local data distributions \citep{fedopt}. Therefore, conventional FL can be viewed as a special case in which temporal evolution collapses to a stationary learning process. This assumption is increasingly restrictive in real-world edge systems, where data continue to emerge after training begins and may evolve as devices encounter new users, contexts, classes, or operating conditions \citep{cl1, cl2}. Federated Continual Learning (FCL) relaxes this assumption by allowing each client to learn from a sequence of incrementally arriving tasks or data distributions while collaboratively retaining and transferring knowledge across the federation \citep{fedweit, fccl, target,mfcl,fedcil,tfcl, af-fcl, fedcbdr}.

The continual and federated nature of FCL poses two fundamental challenges: preserving knowledge over time and learning across heterogeneous clients. Existing FCL research has primarily focused on catastrophic forgetting \citep{forgetting}, aiming to retain global capabilities acquired from earlier tasks as clients continually adapt to newly arriving data \citep{fedweit, fedcil, target, mfcl}. Notably, the dynamics of forgetting are inherently shaped by the heterogeneous environments where the continual adaptation takes place. In standard FL, heterogeneity is commonly characterized by non-IID local data distributions, disparities in computational and communication resources, and varying participation patterns across clients \citep{fedprox,scaffold,fednova, fedopt}. FCL inherits these discrepancies while embedding them within an evolving learning process, where client distributions themselves change as new tasks or data arrive \citep{fclspacialtemporal}. Consequently, heterogeneity in FCL extends beyond cross-client misalignment at a given stage of training to discrepancies associated with continual progression itself. It spans two complementary axes: a cross-client axis capturing disparities among participants, and a temporal axis capturing distributional variation across their evolving learning states.

This temporal dimension becomes particularly pronounced when task workloads differ across clients. Variations in local data volumes and task demands cause clients to progress through tasks at different rates. Even with a shared task sequence and synchronized communication, clients may therefore occupy different learning states during global aggregation. This results in \textbf{task-stream misalignment}, where aggregated updates encode knowledge from different tasks. Related asynchronous FCL studies consider clients encountering tasks at different times or in different orders \citep{fedspace}, whereas we focus on misalignment arising from heterogeneous task workloads. Such cross-state aggregation can introduce \textbf{aggregation bias} and, over continual progression, contribute to \textbf{global knowledge drift}.

Existing FCL methods primarily address forgetting and knowledge transfer, but do not explicitly account for workload-induced misalignment in client task progression. Addressing this challenge calls for a shared geometric reference that maintains consistent class representations across different learning states. Neural collapse provides a motivation for such geometry: during the terminal phase of balanced classification, class means and classifier directions tend toward a simplex Equiangular Tight Frame (ETF), characterized by uniformly separated class directions \citep{papyan2020prevalence}. Inspired by this structure, we propose \textbf{TARDIS} (\textbf{T}emporal-\textbf{A}nchored \textbf{R}epresentation Alignment for \textbf{D}rift-\textbf{I}nhibiting \textbf{S}tabilization), which progressively constructs a globally shared ETF as new classes emerge. By aligning local representations to common class anchors, TARDIS maintains representational consistency across heterogeneous client learning states, mitigating the effects of temporal misalignment. We summarize our contributions as follows:
\vspace{-6.5pt}
\begin{itemize}
    \item We investigate \textbf{temporal heterogeneity} in FCL, revealing how heterogeneous task workloads induce aggregation bias and global knowledge drift.
    \item We propose \textbf{TARDIS}, which progressively constructs a shared ETF to maintain representational consistency across heterogeneous client learning states.
    \item Experiments on four benchmarks demonstrate improved knowledge retention and geometric consistency, with an optional data-free extension for settings without stored exemplars.
\vspace{-3mm}
\end{itemize}
\vspace{-4mm}
\section{Related Work}
\vspace{-3mm}
\subsection{Federated Continual Learning}
Continual learning enables models to learn from sequentially evolving tasks while retaining prior knowledge, with common approaches including regularization, distillation, parameter isolation, and replay \citep{forgetting,icarl,parisi2019continual,li2017learning,shin2017continual,mirzadeh2020understanding,de2021continual}. FCL extends this setting to decentralized clients with evolving local data streams, requiring knowledge preservation and transfer across the federation. Existing methods address this through parameter decomposition and selective transfer \citep{fedweit}, distillation \citep{cfed,fccl}, generative or data-free replay \citep{fedcil,target,mfcl}, and task tracing \citep{tfcl}. Recent approaches further consider heterogeneous client knowledge through selective forgetting, class-aware interaction, multi-scale expertise, and balanced replay \citep{af-fcl,xu2026c,yi2026federated,fedcbdr}. However, these methods largely presume comparable task progression across clients, whereas heterogeneous task demands can place clients at different stages of continual learning.

\subsection{Heterogeneous Federated Learning}
The distributed nature of FL induces substantial heterogeneity across clients, spanning statistical, system, participation, and model dimensions \citep{li2020federated,zhu2021federated,ye2023heterogeneous}. Existing work addresses non-IID optimization through proximal regularization, drift correction, normalized aggregation, dynamic regularization, representation alignment, and client-specific normalization \citep{fedprox,scaffold,fednova,feddyn,moon,fedbn}, primarily under stationary local learning objectives. FCL further couples such cross-client heterogeneity with continually evolving local knowledge, with recent studies considering conflicting knowledge, class imbalance, and dynamic distribution shifts \citep{af-fcl,fclspacialtemporal,xu2026c,fedcbdr}. Nevertheless, these formulations primarily characterize heterogeneity through differences in client data, systems, or acquired knowledge, often assuming broadly aligned temporal progression. Heterogeneous task workloads can break this alignment, introducing persistent progression disparities even under synchronized communication. Related asynchronous FCL settings also involve misaligned client learning states, but differ in their sources of temporal misalignment, as discussed in Appendix~\ref{app:afcl_related}.

\subsection{Neural Collapse}
\label{sec:rw-nc}

\citet{papyan2020prevalence} observed that deep classifiers on balanced data converge toward a regular last-layer geometry in which within-class variability collapses, class means form a simplex ETF, and classifier directions align with them. Building on this, \citet{yang2022inducing} fix the classifier as a simplex ETF to preserve this geometry under class imbalance. In FL, the same principle has been used to mitigate classifier bias under non-IID data \citep{fedetf}, with extensions to long-tailed \citep{fedloge, yan2025you}, personalized \citep{du2025decoupling}, and multi-label \citep{peng2025neural} settings. CL methods further use ETF geometry as stable and well-separated class targets across sequential tasks, typically assume a known label space, reserving vertices for future classes \citep{yang2023ncfscil}, maintaining a fixed terminus \citep{yang2023terminus}, or incorporating fixed prototypes into contrastive learning \citep{dang2025fnc2}; \citet{wang2025pronc} instead expand the ETF as new classes appear while limiting displacement of existing targets. However, FCL places a different demand on ETF geometry, requiring class anchors to remain mutually consistent across distributed clients as the knowledge space evolves throughout training.

\section{Preliminaries}
\subsection{Problem Formulation: Federated Temporal Heterogeneity}
\label{sec: prob-def}
\begin{figure}[h]
    \centering
    \includegraphics[width=0.8\linewidth]{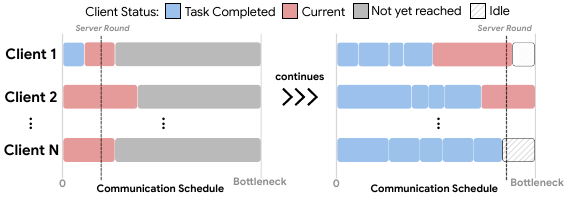}
    \caption{Example of temporal heterogeneity in FCL at early (left) and later (right) training stages. Clients follow heterogeneous per-task round budgets, causing different progression rates. A client that completes its sequence goes idle, awaiting the remaining clients, while the slowest client determines the overall communication horizon.}
    \label{fig:temporal_heterogeneity}
    \vspace{-3mm}
\end{figure}

We consider an FCL system of $N$ clients learning a sequence of $T$ tasks under a central server. Unlike conventional FCL with synchronized task transitions, clients may hold heterogeneous per-task workloads and therefore progress through continual learning at different rates. We term the resulting disparity in learning states \emph{temporal heterogeneity}, which introduces persistent misalignment into local adaptation and global aggregation.

\textbf{Setup.}
Clients are indexed by $i \in \{1,\dots,N\}$ and tasks by
$\mathcal{T}=(\tau_0,\dots,\tau_{T-1})$, where task $\tau_t$ has label space
$\mathcal{C}_t$ with $\mathcal{C}_t \cap \mathcal{C}_{t'}=\varnothing$ for
$t\neq t'$. For each class $c\in\mathcal{C}_t$, client allocation proportions
are sampled from a symmetric Dirichlet distribution
$\mathrm{Dir}(\alpha\mathbf{1}_N)$, and class-$c$ samples are distributed
across the $N$ clients accordingly. This produces client partition
$\mathcal{D}_{i,t}$ with size $n_{i,t}=|\mathcal{D}_{i,t}|$. Smaller $\alpha$
yields more imbalanced allocations and hence greater disparities in local task
volumes. Learning proceeds over communication rounds $r=1,\dots,R$, with $E_{\mathrm{loc}}$ local epochs and batch size $B$. At round $r$, the server maintains global model parameters
$\theta^{(r)}$ and aggregates updates from participating clients,
whose local parameters are denoted by $\theta_i^{(r)}$.

\textbf{Per-task client workload.}
Each client is assigned a task-specific round budget $R_{i,t}$, denoting the number of communication rounds spent on task $\tau_t$:
\begin{equation}
  R_{i,t} \;=\; \max\!\left(1,\ \left\lceil \frac{E_{\mathrm{loc}}\,n_{i,t}}{B} \right\rceil\right),
  \label{eq:round-budget}
\end{equation}
where $E_{\mathrm{loc}}$ is the number of local epochs, $B$ the batch size, and $n_{i,t}$ the local task volume. Dirichlet-induced differences in $n_{i,t}$ yield unequal round budgets, causing clients to transition between tasks at different communication rounds.

\textbf{Temporal heterogeneity.}
Let $\mathcal{A}(r)=\{i:r\le\sum_{t=0}^{T-1}R_{i,t}\}$ denote the active clients at round $r$.
For $i\in\mathcal{A}(r)$, let $\phi_i(r)\in\{0,\dots,T-1\}$ denote the task client $i$ is engaged on,
\begin{equation}
  \phi_i(r) \;=\; \max\Bigl\{\, t\in\{0,\dots,T-1\} \;:\;
  \textstyle\sum_{s=0}^{t-1} R_{i,s} \,<\, r \Bigr\},
  \qquad \textstyle\sum_{s=0}^{-1} R_{i,s} \triangleq 0 ,
  \label{eq:task-index}
\end{equation}
i.e., the highest task whose starting round precedes $r$. A system is
\emph{temporally heterogeneous} when active clients do not all share the same task index at some round,
\begin{equation}
  \exists\, r \ \ \text{s.t.}\ \ 
  \bigl|\{\phi_i(r) : i \in \mathcal{A}(r)\}\bigr| > 1 .
  \label{eq:temporal-het}
\end{equation}
Because the budgets $R_{i,t}$ differ with the local volumes $n_{i,t}$,
this condition can arise under $\mathrm{Dir}(\alpha)$ partitioning.
The total horizon is set by the slowest client,
$R = \max_i \sum_{t=0}^{T-1} R_{i,t}$.

\textbf{Observation I: Cross-state aggregation under temporal misalignment.}
As visualized in Figure \ref{fig:temporal_heterogeneity}, temporal heterogeneity extends conventional cross-client heterogeneity to the learning-state dimension. At round $r$, clients with $\phi_i(r)\neq\phi_j(r)$ optimize distinct task objectives over disjoint label spaces:
\begin{equation}
P_i(X,Y\mid\phi_i(r))
\neq
P_j(X,Y\mid\phi_j(r)),
\qquad
\mathcal{C}_{\phi_i(r)}
\cap
\mathcal{C}_{\phi_j(r)}
=
\varnothing.
\label{eq:cross-state}
\end{equation}
Global aggregation therefore combines updates from different stages of knowledge acquisition, potentially introducing cross-state interference and bias toward more influential task states.

\textbf{Observation II: Cumulative global knowledge drift.}
Temporal misalignment can persist across communication rounds, causing updates from different task states to repeatedly interact through global aggregation. Such interactions can amplify local forgetting and cross-state interference, contributing to cumulative drift in globally learned knowledge.

\subsection{Continual-Learning Objective and Evaluation Protocols}
At round $r$, client $i$ receives new training data only from its current
partition $\mathcal{D}_{i,\phi_i(r)}$, while its model is expected to retain
predictive performance on all previously encountered tasks. For candidate
parameters $\theta$, we express this requirement as the task-balanced
historical risk:
\begin{equation}
  \mathcal{R}_i^{(r)}(\theta)
  \;=\;
  \frac{1}{\phi_i(r)+1}
  \sum_{s=0}^{\phi_i(r)}
  \mathbb{E}_{(\mathbf{x},y)\sim\mathcal{D}_{i,s}}
  \bigl[\ell(g_{\theta}(\mathbf{x}),y)\bigr],
  \label{eq:client-historical-risk}
\end{equation}
where $g_{\theta}(\mathbf{x})$ denotes the vector of class scores. The
protocols below differ only in which classes participate in prediction.
Because past partitions cannot be revisited, minimizing the current-task term
of Eq.~\ref{eq:client-historical-risk} can increase its past-task terms,
giving rise to continual forgetting.

We report the same learned model under two protocols. For a test sample from
task $\tau_s$ ($s\le t$, with $\tau_0,\dots,\tau_t$ the evaluation history),
Task-incremental learning (Task-IL) is given the task identity and restricts prediction to that task's
label space,
\begin{equation}
  \hat{y}_{\mathrm{TIL}}
  \;=\;
  \arg\max_{c\in\mathcal{C}_s} g_{\theta}(\mathbf{x})_c ,
  \label{eq:task-il-prediction}
\end{equation}
while Class-IL withholds task identity and predicts over every class observed
so far,
\vspace{-3mm}
\begin{equation}
  \hat{y}_{\mathrm{CIL}}
  \;=\;
  \arg\max_{c\in\mathcal{C}_{0:t}} g_{\theta}(\mathbf{x})_c,
  \qquad
  \mathcal{C}_{0:t} \;=\; \bigcup_{u=0}^{t}\mathcal{C}_u .
  \label{eq:class-il-prediction}
\end{equation}
Task-IL therefore measures within-task discrimination alone, whereas Class-IL
additionally requires scores learned by clients at different task states to
remain comparable on a common scale -- a requirement that motivates the shared
class geometry introduced next.

\subsection{Neural Collapse}
\vspace{-2mm}
\label{sec:nc}
Let $f_{\theta}(\mathbf{x})\in\mathbb{R}^{d}$ denote the penultimate feature representation, $\boldsymbol{\mu}_c$ its class $c$ mean, $\boldsymbol{\mu}_G$ the global mean, and $\mathbf{w}_c$ the corresponding classifier direction. In the terminal phase of balanced classification, neural collapse (NC) describes a highly structured representation geometry characterized by four properties \citep{papyan2020prevalence}:

\begin{description}
\item[\textnormal{(NC1)}] \emph{Variability collapse.}
Within-class features concentrate around their class mean $\boldsymbol{\mu}_c$.

\item[\textnormal{(NC2)}] \emph{Simplex ETF structure.}
The centered class means $\boldsymbol{\mu}_c-\boldsymbol{\mu}_G$ become equinorm and equiangular, converging to a simplex Equiangular Tight Frame (ETF).

\item[\textnormal{(NC3)}] \emph{Self-duality.}
Classifier directions align with the centered class means,
$\mathbf{w}_c \propto \boldsymbol{\mu}_c-\boldsymbol{\mu}_G$.

\item[\textnormal{(NC4)}] \emph{Nearest-class-center prediction.}
Classification reduces to selecting the class center nearest to $f_{\theta}(\mathbf{x})$.
\end{description}

Writing $\mathbf{E}=[\mathbf{e}_1,\dots,\mathbf{e}_K]\in\mathbb{R}^{d\times K}$ for the ETF of $K$ classes, we use this construction for $d\ge K$:
\begin{equation}
\mathbf{E} = \sqrt{\tfrac{K}{K-1}}
\mathbf{U}\Bigl(\mathbf{I}_K - \tfrac{1}{K}\mathbf{1}_K\mathbf{1}_K^{\top}\Bigr),
\qquad \mathbf{U}^{\top}\mathbf{U} = \mathbf{I}_K,
\label{eq:etf}
\end{equation}
whose columns are unit-norm and equiangular, with the maximal pairwise
separation attainable under the simplex constraint:
$\mathbf{e}_c^{\top}\mathbf{e}_{c'} = -\tfrac{1}{K-1}$ for every $c \neq c'$.
The geometry is therefore fixed by $K$ alone up to the choice of orthonormal
basis $\mathbf{U}$, which sets its orientation in $\mathbb{R}^d$.

These properties motivate complementary components of TARDIS. NC2 provides the simplex ETF as the target class geometry, while NC3 supports aligning classifier directions with the same frame. NC1 further justifies representing each class by a single vertex as within-class features concentrate, and NC4 supports using the resulting geometry for classification.

\textbf{Fixed ETF classifier.}
Following the fixed-ETF principle of \citet{yang2022inducing}, TARDIS uses the
current ETF as the classifier during each local optimization round,
$g_{\theta}(\mathbf{x})_c=\mathbf{e}_c^{\top} f_{\theta}(\mathbf{x}).$
The classifier directions remain fixed within that round, while the ETF itself
may be updated between rounds as the global class space expands and the server
broadcasts a new frame. Local representations are aligned to the current class
anchor through dot regression. For unit-norm vectors $\mathbf{a}$ and
$\mathbf{b}$,
\begin{equation}
  \mathcal{D}_{\mathrm{DR}}(\mathbf{a}, \mathbf{b}) \;=\;
  \tfrac{1}{2}\bigl(\mathbf{a}^{\top}\mathbf{b} - 1\bigr)^{2},
  \qquad \lVert\mathbf{a}\rVert_2 = \lVert\mathbf{b}\rVert_2 = 1,
  \label{eq:dr}
\end{equation}
and we use
$\mathcal{D}_{\mathrm{DR}}(\hat{f}_{\theta}(\mathbf{x}),\mathbf{e}_y)$,
where
$\hat{f}_{\theta}(\mathbf{x})=
f_{\theta}(\mathbf{x})/\lVert f_{\theta}(\mathbf{x})\rVert_2$.
The shared class-to-vertex mapping therefore provides a common geometric
reference across heterogeneous client states, forming the basis of the
progressive anchoring mechanism in Section~\ref{sec:method}.
\vspace{-3mm}

\begin{figure*}[h]
\centering
\includegraphics[width=\textwidth]{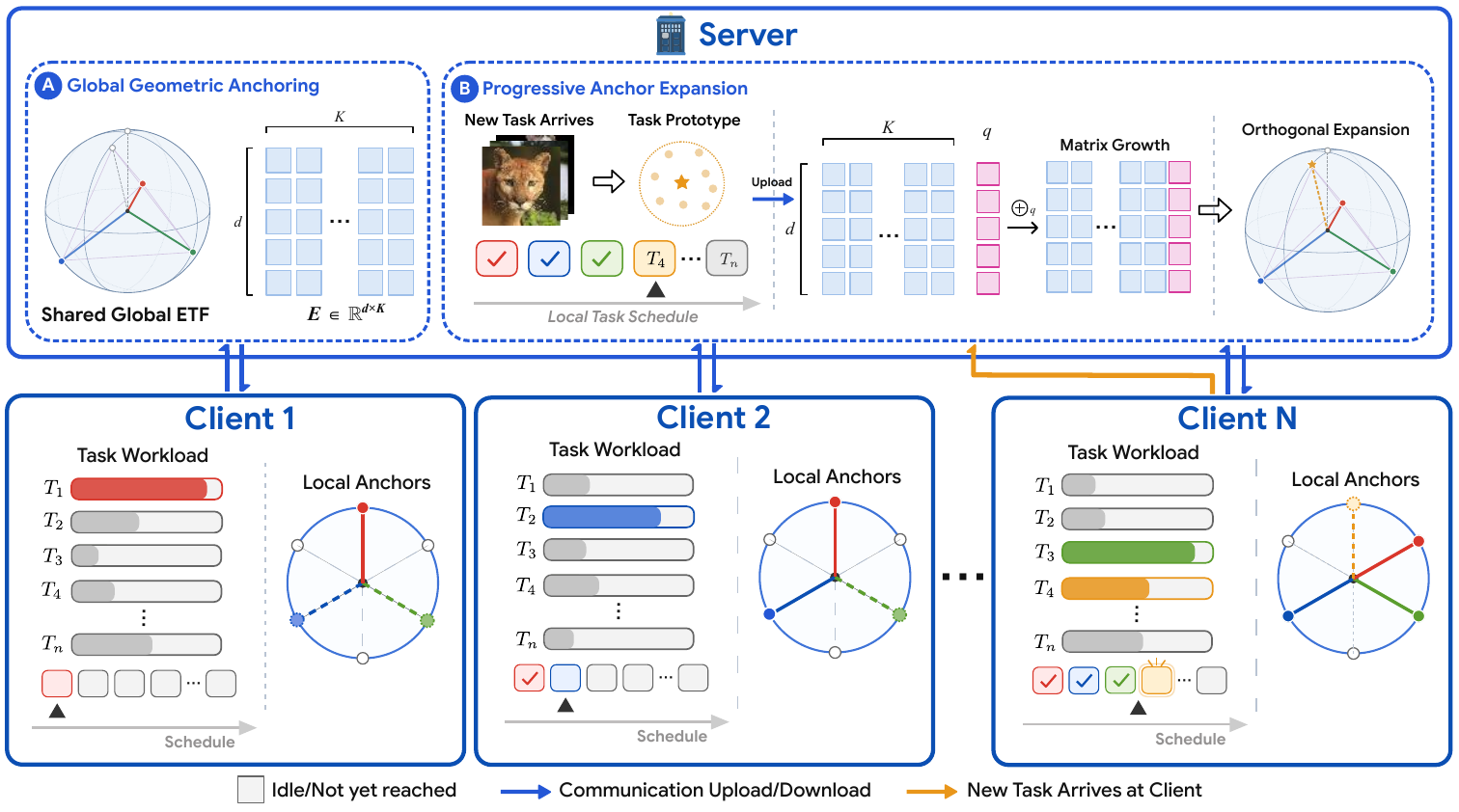}
\caption{\textbf{Overview of TARDIS.}
\textbf{(A)} A globally shared ETF $\mathbf{E}\in\mathbb{R}^{d\times K}$ provides coordinated class anchors across heterogeneous client states.
\textbf{(B)} As continual learning introduces new classes, the server progressively expands the ETF over the evolving knowledge space and broadcasts the updated geometry to clients, which align their local representations to the anchors available at their current learning states.}
\label{fig:tardis_overview}
\vspace{-5mm}
\end{figure*}

\section{Method}
\label{sec:method}
\subsection{Temporal-Anchored Alignment via ETF Vertex Anchoring}
\label{sec:etf}
Clients with heterogeneous task workloads may reach task boundaries
at different communication rounds, causing updates from different
learning states to be aggregated together. TARDIS addresses this
misalignment through a globally shared ETF, providing consistent
class anchors across clients. As illustrated in
Figure~\ref{fig:tardis_overview}, the server first recovers the ETF
orientation from learned representations and progressively expands
the geometry as new classes appear.

\textbf{Recovering the base orientation.}
Equation~\ref{eq:etf} leaves the orientation matrix $\mathbf{U}$ unspecified. Rather than using a random orientation, which would require unnecessary representation rotation, TARDIS estimates $\mathbf{U}$ from the federation's learned features. Before constructing the base frame, clients train with the standard federated objective. Upon completing a base task, client $i$ uploads the sum of its normalized penultimate features and sample count for each $c \in \mathcal{C}_t$. The server aggregates these statistics into sample-weighted class means $\bar{\boldsymbol{\mu}}_c$ and collects their centered, normalized forms in $\tilde{\mathbf{M}}\in\mathbb{R}^{K_b\times d}$. The base orientation is obtained by
\begin{equation}
  \mathbf{A} \;=\; \sqrt{\tfrac{K_b-1}{K_b}}\;\tilde{\mathbf{M}}^{\top}
  \Bigl(\mathbf{I}_{K_b} - \tfrac{1}{K_b}\mathbf{1}\mathbf{1}^{\top}\Bigr)^{+},
  \qquad
  \mathbf{U} \;=\; \arg\min_{\mathbf{V}^{\top}\mathbf{V} = \mathbf{I}}
  \lVert \mathbf{V} - \mathbf{A} \rVert_{F}
  \;=\; \mathbf{P}\mathbf{Q}^{\top},
  \label{eq:base-orientation}
\end{equation}
where $\mathbf{A}=\mathbf{P}\boldsymbol{\Sigma}\mathbf{Q}^{\top}$ is a thin SVD. The resulting $\mathbf{U}$ is the orthonormal orientation closest to the empirical class geometry, from which the base ETF is constructed via equation~\ref{eq:etf}. Construction begins once a fraction $\rho_{\mathrm{base}}$ of clients has deposited the required statistics; clients completing the base phase earlier remain idle until the frame becomes available.

\textbf{Progressive expansion.}
When new classes appear, the server augments the existing basis with $\lvert\mathcal{C}_t\rvert$ orthonormal directions using Gram-Schmidt,
$\mathbf{U}\leftarrow[\mathbf{U},\mathbf{U}_{\perp}]$,
and recomputes $\mathbf{E}$ through equation~\ref{eq:etf}. The previously established basis directions are retained, while re-centering and re-scaling update the complete ETF to accommodate the enlarged class space. The updated frame is broadcast to all clients, each of which uses the subset of anchors corresponding to the knowledge it has reached. Additionally, an ablation of the base orientation and expansion strategy is provided in Appendix~\ref{app:etf-expand}, showing the benefit of empirical initialization and progressive ETF growth over simpler random or pre-allocated alternatives.

\textbf{Anchoring the client objective.}
For a client learning task $\tau_t$, TARDIS combines within-task discrimination, ETF alignment, and representation distillation. An auxiliary classification head $h_\theta$ provides cross-entropy supervision during training. For minibatch
$\mathcal{B}\subset\mathcal{D}_{i,t}$, let
$\hat{f}_{\theta}\equiv\hat{f}_{\theta}(\mathbf{x})$
and
$\hat{f}^{\,\mathrm{old}}
\equiv\hat{f}_{\theta_{i,\mathrm{old}}}(\mathbf{x})$,
where $\theta_{i,\mathrm{old}}$ denotes the frozen
model saved after the client's previous task.
The local objective is
\begin{equation}
  \mathcal{L}
  \;=\;
  \mathbb{E}_{(\mathbf{x},y)\sim\mathcal{B}}
  \Bigl[
    \lambda_{\mathrm{ce}}\,
    \ell_{\mathrm{CE}}\bigl(h_{\theta}(\mathbf{x})\big|_{\mathcal{C}_t},\, y\bigr)
    \;+\;
    \lambda_{\mathrm{al}}\,
    \mathcal{D}_{\mathrm{DR}}\bigl(\hat{f}_{\theta},\, \mathbf{e}_{y}\bigr)
    \;+\;
    \lambda_{\mathrm{ds}}\,
    \mathcal{D}_{\mathrm{DR}}\bigl(\hat{f}_{\theta},\, \hat{f}^{\,\mathrm{old}}\bigr)
  \Bigr],
  \label{eq:client-objective}
\end{equation}
where $h_{\theta}(\mathbf{x})\big|_{\mathcal{C}_t}$ denotes the logits
restricted to the current task's classes, and $\lambda_{\mathrm{ce}}$, $\lambda_{\mathrm{al}}$,
$\lambda_{\mathrm{ds}}$ weight the cross-entropy, alignment, and distillation
terms respectively. The distillation term is omitted for $t=0$. The masked
cross-entropy term provides within-task discrimination through an auxiliary
head $h_{\theta}$, while the alignment term attracts each normalized
representation toward its globally assigned ETF vertex. Since class separation
is already encoded by the simplex geometry, no explicit repulsion between
vertices is required. The distillation term further constrains representation
changes relative to the previous-task model.

Crucially, $\mathbf{e}_y$ depends only on class identity. Clients occupying different learning states therefore optimize within the same global coordinate system, reducing representation inconsistency caused by temporal misalignment. The auxiliary head is used only during training and for the inversion objective below. At inference, predictions use the ETF classifier
$g_{\theta}(\mathbf{x})_c=\mathbf{e}_c^{\top}f_{\theta}(\mathbf{x})$,
with the candidate classes restricted according to the Task-IL or Class-IL protocol.

\subsection{Data-Free Extension for ETF Anchoring}

To accommodate settings where historical exemplars cannot be retained, we introduce an optional data-free extension of TARDIS. Since Eq.~\ref{eq:client-objective} directly anchors only classes present in the current batch, synthetic old-class samples provide additional alignment and distillation signals without storing historical raw samples.

\textbf{Inverting the frozen model.}
After task $\tau_t$, client $i$ trains a lightweight conditional generator
$G_{\psi}(\mathbf{z},y)$ for $y\in\mathcal{C}_{0:t}$ against its frozen local model. Following DeepInversion~\citep{yin2020dreaming}, we optimize a batch of
$B_G$ samples $\mathbf{x}_j = G_\psi(\mathbf{z}_j, y_j)$, with labels $y_j$
drawn uniformly from $\mathcal{C}_{0:t}$ and noise latents $\mathbf{z}_j$ sampled
from the generator's prior, to match their target class and the teacher's
stored BatchNorm statistics; an entropy term~\citep{chen2019dafl} encourages
diversity across the batch:
\begin{equation}
  \mathcal{L}_{G}
  \;=\;
  \frac{1}{B_G}\sum_{j=1}^{B_G}
  \ell_{\mathrm{CE}}\bigl(h_{\theta}(\mathbf{x}_j),\, y_j\bigr)
  \;+\;
  \beta \sum_{\ell}
  \Bigl(
    \bigl\lVert \boldsymbol{\mu}_{\ell} - \tilde{\boldsymbol{\mu}}_{\ell} \bigr\rVert^{2}
    +
    \bigl\lVert \boldsymbol{\sigma}^{2}_{\ell} - \tilde{\boldsymbol{\sigma}}^{2}_{\ell} \bigr\rVert^{2}
  \Bigr)
  \;-\;
  \eta\, H\bigl(\bar{p}\bigr),
  \label{eq:inversion}
\end{equation}
where $\boldsymbol{\mu}_\ell, \boldsymbol{\sigma}^2_\ell$ are the batch
statistics of $\{\mathbf{x}_j\}$ at layer $\ell$, $\tilde{\boldsymbol{\mu}}_\ell,
\tilde{\boldsymbol{\sigma}}^2_\ell$ the teacher's corresponding running
statistics, and $\bar{p} = \tfrac{1}{B_G}\sum_{j=1}^{B_G}
\operatorname{softmax}(h_\theta(\mathbf{x}_j))$ the batch-averaged
prediction. No real samples are used; the generator is retrained at each task
boundary and remains entirely client-local.

\textbf{Data-free replay.}
During subsequent optimization, labels are sampled uniformly from completed classes and synthetic inputs
$\mathbf{x}^{f}=G_{\psi}(\mathbf{z},y^{f})$
are generated on demand. They participate only in the alignment and distillation terms of equation~\ref{eq:client-objective}, preserving old feature-to-anchor relations without affecting the current-task auxiliary classifier.

\textbf{Decoupling replay coverage from optimization balance.}
Synthetic samples contribute only to the alignment and distillation losses,
together with the real current-task samples $\mathbf{x}^r\in\mathcal{B}$.
Let $B_r=|\mathcal{B}|$ and $B_f$ denote the real and synthetic batch sizes,
and let $\mathcal{L}_q(\mathbf{x}^r)$ and $\mathcal{L}_q(\mathbf{x}^f)$ denote
the corresponding batch-averaged losses for
$q\in\{\mathrm{al},\mathrm{ds}\}$. Direct concatenation couples replay
coverage with optimization weight: increasing $B_f$ to cover more old classes
also increases the synthetic contribution to the loss. We instead combine the
two contributions separately,
\begin{equation}
\tilde{\mathcal{L}}_{q}
=\frac{
\mathcal{L}_{q}(\mathbf{x}^{r})+\omega_{q}\mathcal{L}_{q}(\mathbf{x}^{f})
}{1+\omega_{q}},
\qquad
q \in \{\mathrm{al},\mathrm{ds}\},
\label{eq:decoupled}
\end{equation}
where, in Eq.~\ref{eq:client-objective},
$\lambda_{\mathrm{al}}\tilde{\mathcal{L}}_{\mathrm{al}}$ and
$\lambda_{\mathrm{ds}}\tilde{\mathcal{L}}_{\mathrm{ds}}$ replace the original
alignment and distillation contributions, respectively. The synthetic batch
size $B_f$ therefore controls replay coverage, while
$\omega_{\mathrm{al}}$ and $\omega_{\mathrm{ds}}$ independently control its
optimization strength; setting $\omega_q=B_f/B_r$ recovers the
batch-size-weighted average obtained by direct concatenation. We denote the
resulting data-free variant TARDIS$_{\mathrm{DF}}$ and evaluate it alongside
buffer-based TARDIS.

\begin{table*}[t]
\centering
\small
\setlength{\tabcolsep}{6pt}
\renewcommand{\arraystretch}{1.35}
\caption{Main results across four benchmarks under the \textbf{Task-IL} and \textbf{Class-IL} settings, reported as mean $\pm$ std over three random seeds. Each cell reports accuracy (Acc, \%, top) and \textcolor{black!55}{\textbf{forgetting}} (F, \%, bottom); higher Acc and lower F indicate better performance. \textbf{Bold} and \underline{underline} indicate the best and second-best accuracy per column.}
\label{tab:main_results}
\resizebox{0.9\textwidth}{!}{%
\begin{tabular}{l cc cc cc cc}
\toprule
\multirow{2}{*}{\textbf{Method}} & \multicolumn{2}{c}{\textbf{Split-CIFAR-10}} & \multicolumn{2}{c}{\textbf{Split-CIFAR-100}} & \multicolumn{2}{c}{\textbf{Split-EMNIST}} & \multicolumn{2}{c}{\textbf{Split-TinyImageNet}} \\
\cmidrule(lr){2-3} \cmidrule(lr){4-5} \cmidrule(lr){6-7} \cmidrule(lr){8-9}
 & Task-IL & Class-IL & Task-IL & Class-IL & Task-IL & Class-IL & Task-IL & Class-IL \\
\midrule
\baseline{FedAvg}{AISTATS, 2017} & \metricpair{84.40}{2.04}{8.75}{1.07} & \metricpair{31.51}{2.52}{24.57}{1.71} & \metricpair{64.19}{0.23}{21.88}{0.20} & \metricpair{20.65}{0.19}{37.40}{0.59} & \metricpair{85.77}{0.92}{11.97}{0.90} & \metricpair{28.54}{0.81}{51.91}{0.57} & \metricpair{27.35}{0.82}{39.97}{0.73} & \metricpair{9.45}{0.37}{40.65}{0.73} \\
\addlinespace
\baseline{FedProx}{MLSys, 2020} & \metricpair{84.95}{0.91}{9.66}{0.47} & \metricpair{29.34}{1.01}{32.18}{2.53} & \metricpair{65.27}{0.26}{20.84}{0.36} & \metricpair{20.84}{0.38}{36.98}{0.22} & \metricpair{83.91}{0.67}{13.99}{0.58} & \metricpair{27.49}{1.33}{53.11}{1.60} & \metricpair{26.69}{1.47}{38.16}{2.22} & \metricpair{8.49}{1.12}{39.92}{2.52} \\
\midrule
\baseline{FedWeIT}{ICML, 2021} & \metricpair{52.87}{1.13}{12.25}{1.22} & \metricpair{45.85}{0.84}{10.46}{0.83} & \metricpair{25.06}{0.35}{16.49}{0.41} & \metricpair{22.56}{1.32}{16.64}{0.96} & \metricpair{32.25}{1.34}{20.55}{1.93} & \metricpair{29.44}{1.24}{20.46}{1.14} & \metricpair{8.87}{0.81}{4.33}{0.36} & \metricpair{6.77}{0.49}{4.06}{0.57} \\
\addlinespace
\baseline{TARGET}{ICCV, 2023} & \metricpair{85.01}{0.09}{7.70}{0.15} & \metricpair{24.75}{1.15}{19.97}{1.41} & \metricpair{48.37}{1.50}{28.01}{1.82} & \metricpair{6.39}{1.14}{22.69}{0.48} & \metricpair{80.50}{1.76}{16.86}{2.07} & \metricpair{22.03}{2.69}{31.27}{1.71} & \metricpair{16.11}{0.36}{27.39}{2.23} & \metricpair{4.12}{0.51}{10.95}{0.52} \\
\addlinespace
\baseline{MFCL}{NeurIPS, 2023} & \metricpair{82.74}{0.39}{10.97}{0.63} & \metricpair{29.72}{1.94}{43.79}{0.61} & \metricpair{71.97}{0.92}{11.64}{0.86} & \metricpair{26.20}{0.44}{30.79}{0.74} & \metricpair{89.58}{1.10}{8.86}{1.03} & \metricpair{48.13}{3.68}{45.61}{4.11} & \metricpair{40.67}{0.88}{23.78}{1.67} & \metricpair{12.90}{1.23}{42.71}{2.40} \\
\addlinespace
\baseline{AF-FCL}{ICLR, 2024} & \metricpair{78.55}{1.84}{12.69}{1.27} & \metricpair{19.25}{0.16}{45.50}{4.96} & \metricpair{44.78}{1.62}{37.36}{1.54} & \metricpair{9.99}{0.26}{70.11}{0.27} & \metricpair{89.79}{2.05}{8.33}{2.20} & \metricpair{20.80}{1.32}{74.51}{0.95} & \metricpair{19.56}{0.43}{41.84}{0.67} & \metricpair{6.71}{0.26}{54.63}{0.32} \\
\addlinespace
\baseline{FedCBDR}{NeurIPS, 2025} & \metricpair{91.87}{0.52}{3.08}{0.64} & \metricpair{25.51}{3.02}{84.90}{2.61} & \metricpair{71.55}{1.56}{16.46}{1.84} & \metricpair{13.48}{0.38}{79.35}{0.55} & \metricpair{96.35}{0.44}{1.93}{0.22} & \metricpair{45.16}{0.15}{59.65}{0.52} & \metricpair{33.33}{0.47}{38.52}{0.96} & \metricpair{9.56}{0.14}{64.76}{0.44} \\
\addlinespace
\baseline{FEAT$_F$}{CVPR, 2026} & \metricpair{91.08}{0.68}{5.12}{0.96} & \metricpair{28.46}{4.49}{73.57}{3.20} & \metricpair{40.86}{0.47}{29.14}{1.21} & \metricpair{10.62}{0.18}{51.70}{1.23} & \metricpair{90.69}{0.89}{8.08}{0.98} & \metricpair{45.45}{1.85}{52.30}{1.38} & \metricpair{20.60}{0.61}{42.19}{0.51} & \metricpair{7.52}{0.24}{51.22}{0.65} \\
\midrule
\textbf{TARDIS (DF)} & \metricpair{\underline{92.54}}{0.22}{1.20}{0.71} & \metricpair{\underline{49.81}}{0.32}{8.70}{1.40} & \metricpair{\textbf{78.02}}{0.10}{5.90}{0.12} & \metricpair{\underline{33.44}}{0.18}{22.44}{0.84} & \metricpair{\underline{97.75}}{0.03}{0.38}{0.01} & \metricpair{\underline{72.30}}{1.20}{10.48}{1.12} & \metricpair{\textbf{49.51}}{0.63}{13.21}{0.94} & \metricpair{\textbf{19.60}}{0.57}{17.80}{0.57} \\
\addlinespace
\textbf{TARDIS} & \metricpair{\textbf{93.79}}{0.28}{0.46}{0.20} & \metricpair{\textbf{65.61}}{0.56}{13.52}{0.87} & \metricpair{\underline{76.06}}{0.16}{4.00}{0.30} & \metricpair{\textbf{38.83}}{0.54}{10.91}{0.48} & \metricpair{\textbf{97.96}}{0.01}{0.32}{0.05} & \metricpair{\textbf{85.62}}{0.63}{5.61}{1.22} & \metricpair{\underline{42.68}}{0.70}{6.41}{0.55} & \metricpair{\underline{18.76}}{1.10}{5.13}{1.24} \\
\bottomrule
\end{tabular}}
\vspace{-5mm}
\end{table*}

\vspace{-3mm}
\section{Experiments}
\subsection{Experimental Setup}
\textbf{Baselines.}
We compare TARDIS with two standard FL methods, FedAvg~\citep{fedavg} and FedProx~\citep{fedprox}, and six representative FCL methods: FedWeIT~\citep{fedweit}, TARGET~\citep{target}, MFCL~\citep{mfcl}, AF-FCL~\citep{af-fcl}, FedCBDR~\citep{fedcbdr}, and FEAT\textsubscript{F}~\citep{feat}. All baselines follow the same temporally heterogeneous training schedule, with task-boundary operations triggered according to each client's local progression.

\textbf{Datasets.}
We evaluate on Split-CIFAR10 ($5\times2$ classes) and Split-CIFAR100 ($10\times10$)~\citep{krizhevsky2009learning}, Split-EMNIST ($9\times5$ classes from the 47-class \texttt{balanced} split)~\citep{cohen2017emnist}, and Split-TinyImageNet ($10\times20$)~\citep{le2015tiny}. Classes are first divided into disjoint tasks in index order. Within each task, samples from every class are then distributed across clients independently according to $\mathrm{Dir}(\alpha)$ with $\alpha=0.5$, producing heterogeneous client-specific task volumes and hence different temporal progression rates. We report Task-IL and Class-IL accuracy (equations~\ref{eq:task-il-prediction}--\ref{eq:class-il-prediction}) and average forgetting.  

\textbf{Implementation details.}
TARDIS employs composite-weighted aggregation instead of simple average, details are provided in Appendix~\ref{app:composite-aggregation}. We use the ResNet-18 model as the backbone. Local epochs $E_{\mathrm{loc}}$ and batch size $B$ are fixed per dataset across all methods, full configurations are provided in Appendix~\ref{app:schedule_config}. Exemplar-based methods (FedCBDR, FEAT\textsubscript{F}, and buffer-based TARDIS) use a memory budget of 200 samples per client, while generative methods draw 128 synthetic samples per optimization step. Experiments are conducted with Flower~\citep{beutel2020flower} on four NVIDIA H100 GPUs, using Ray-based simulation backend to manage 10 virtual clients communicating over gRPC. The horizon is set by the slowest client, and results are averaged over three independent runs.

\vspace{-4mm}
\subsection{Main Result}
\textbf{Overall performance.}
Table~\ref{tab:main_results} shows that TARDIS performs consistently well across all four benchmarks and both evaluation protocols. Buffer-based TARDIS achieves the best accuracy on five of eight settings and ranks second on the remaining three, while TARDIS\textsubscript{DF} attains the best results on Split-CIFAR100 Task-IL and both Split-TinyImageNet settings. The gains are particularly pronounced under Class-IL, where TARDIS improves over the strongest baseline by $19.76\%$, $12.63\%$, $37.49\%$, and $5.86\%$ on Split-CIFAR10, Split-CIFAR100, Split-EMNIST, and Split-TinyImageNet, respectively. These results indicate that the shared geometric anchoring is especially effective when knowledge acquired at different learning states must remain globally comparable.

\textbf{Knowledge retention under temporal heterogeneity.}
TARDIS also maintains low forgetting across benchmarks, particularly on Split-CIFAR100 and Split-EMNIST, where it improves both accuracy and retention over existing FCL approaches. Notably, several baselines achieve strong Task-IL accuracy but degrade substantially under Class-IL, suggesting that preserving task-specific knowledge alone is insufficient when temporally misaligned clients contribute to a shared classifier. In contrast, TARDIS maintains a globally coordinated representation space across learning states, yielding substantially stronger Class-IL performance.

\textbf{Data-free replay.}
TARDIS\textsubscript{DF} remains competitive without storing historical samples and achieves the strongest results on the more challenging Split-TinyImageNet benchmark. Although buffer-based TARDIS generally provides better retention, the data-free variant preserves much of the benefit of temporal anchoring, demonstrating that the proposed geometric stabilization is not dependent on access to real replay data.We further analyze the communication and runtime overhead of TARDIS\textsubscript{DF} in Appendix~\ref{tab:cost_df}.

\subsection{Ablation Study}
\label{sec:ablation}
\begin{wraptable}{r}{0.45\columnwidth}
\centering
\footnotesize
\vspace{-5mm}
\caption{\textbf{Ablation for temporal heterogeneity level.}
Smaller $\alpha$ induces stronger workload imbalance and temporal misalignment.}
\label{tab:robust-th}
\setlength{\tabcolsep}{2.2pt}
\renewcommand{\arraystretch}{1.0}
\resizebox{\linewidth}{!}{%
\begin{tabular}{@{}llccc@{}}
\toprule
\multirow{2}{*}{\textbf{Dataset}} &
\multirow{2}{*}{\textbf{Protocol}} &
\multicolumn{3}{c}{\textbf{Dirichlet }$\boldsymbol{\alpha}$} \\
\cmidrule(lr){3-5}
& & 0.3 & 0.5 & 0.7 \\
\midrule
\multirow{2}{*}{CIFAR-100}
& Task-IL
& \metricpair{73.66}{0.48}{4.90}{0.23}
& \metricpair{76.06}{0.16}{4.00}{0.30}
& \metricpair{76.61}{0.61}{3.23}{0.06} \\
& Class-IL
& \metricpair{37.71}{0.42}{10.84}{0.23}
& \metricpair{38.83}{0.54}{10.91}{0.48}
& \metricpair{38.45}{0.31}{11.92}{0.54} \\
\midrule
\multirow{2}{*}{EMNIST}
& Task-IL
& \metricpair{97.80}{0.15}{0.35}{0.02}
& \metricpair{97.96}{0.01}{0.32}{0.05}
& \metricpair{97.41}{0.16}{0.94}{0.07} \\
& Class-IL
& \metricpair{84.84}{0.15}{4.92}{0.17}
& \metricpair{85.62}{0.63}{5.61}{1.22}
& \metricpair{85.70}{0.22}{9.51}{0.40} \\
\bottomrule
\end{tabular}%
}
\vspace{-5mm}
\end{wraptable}

\textbf{Robustness to Temporal Heterogeneity.}
Table~\ref{tab:robust-th} evaluates TARDIS across increasing levels of temporal
heterogeneity. Performance remains consistently stable as $\alpha$ decreases:
accuracy varies by at most $2.95$ points on CIFAR-100 and less than one point
on EMNIST. The consistent Class-IL performance under $\alpha=0.3$ further
demonstrates robustness to substantial variation in client progression.

\begin{figure}[h]
\centering
\begin{subfigure}[b]{0.49\textwidth}
  \centering
  \includegraphics[width=\linewidth]{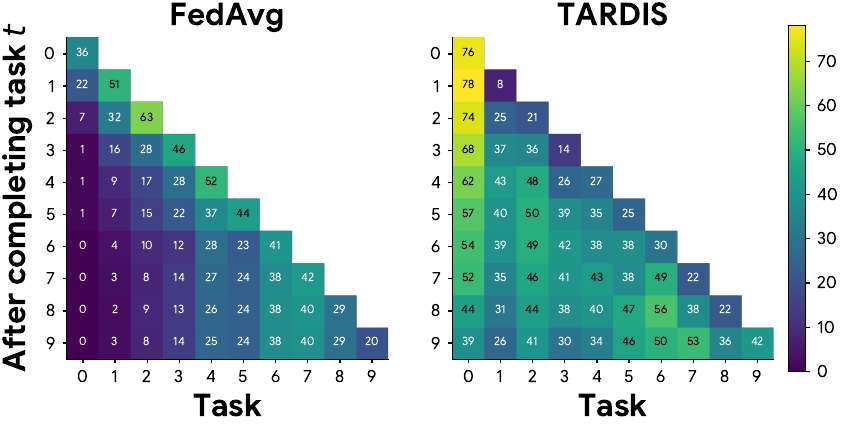}
  \caption{Split-CIFAR100}
  \label{fig:accmat_cifar100}
\end{subfigure}
\hfill
\begin{subfigure}[b]{0.49\textwidth}
  \centering
  \includegraphics[width=\linewidth]{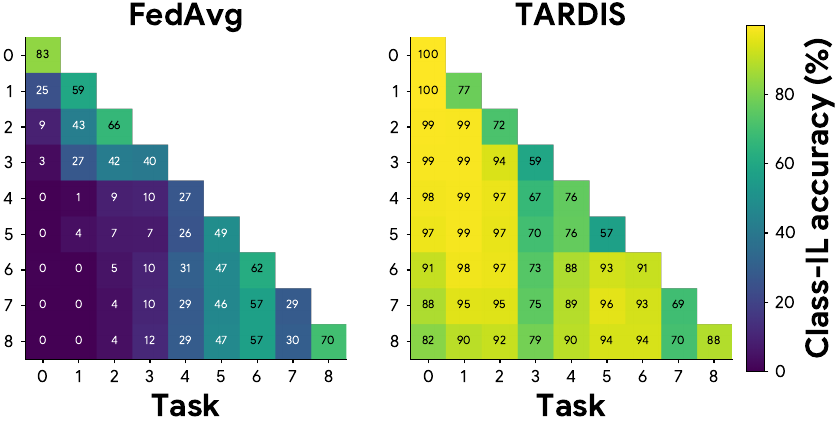}
  \caption{Split-EMNIST}
  \label{fig:accmat_emnist}
\end{subfigure}
\caption{Task-wise Class-IL accuracy throughout continual progression. Row $t$ reports performance on tasks $0,\dots,t$ once all clients have completed task $t$, with cells restricted to $s\le t$ for matched learning states.}
\vspace{-4mm}
\label{fig:acc_matrix}
\end{figure}

\textbf{Knowledge retention across tasks.}
Figure~\ref{fig:acc_matrix} compares TARDIS with FedAvg, which lacks an explicit
geometric anchoring mechanism, by tracking task-wise Class-IL accuracy throughout
continual progression. FedAvg progressively loses performance on earlier tasks as
new knowledge is acquired, whereas TARDIS retains substantially stronger performance
across both benchmarks. The contrast becomes increasingly
pronounced for older tasks, indicating that the shared ETF geometry provides a
persistent reference that stabilizes previously acquired representations over time.

\section{Conclusion}
\vspace{-3mm}
In this work, we study temporal heterogeneity in FCL, where unequal
task workloads cause clients to progress through a shared task sequence
at different rates. We propose TARDIS, which progressively constructs
a shared ETF geometry to maintain representational consistency across
different client learning states. Experiments on four benchmarks demonstrate
improved knowledge retention and geometric consistency, with an optional
data-free extension for settings without stored exemplars. Our current
formulation assumes a shared task order, explicit task boundaries, and
disjoint class spaces. Extending TARDIS to heterogeneous task orders and
task-free learning presents an important direction for future work,
particularly in coordinating class anchors as new knowledge emerges
at different clients without predefined task transitions.


\clearpage
\newpage
\subsection*{AI use statement}
In this work, we used generative AI tools to assist with code debugging during the implementation of our method and to suggest additional ablation topics to investigate. We did not use generative AI tools for other required-disclosure tasks, and the remaining required categories were not applicable to this work. Additionally, we used generative AI tools to suggest experimental parameters, identify relevant literature, and refine several subsection titles to improve readability. All experimental parameters were independently evaluated and selected through our own experiments, while the selection, organization, and formatting of the literature were conducted by the authors. All AI-assisted outputs were reviewed by the authors, who take full responsibility for the final content, claims, code, and experimental results presented in this work.

\bibliography{iclr2027_conference}
\bibliographystyle{iclr2027_conference}

\clearpage
\newpage
\appendix
\section{Appendix}

\subsection{Additional Discussion}
\subsubsection{Related Work of Asynchronous Federated Continual Learning}
\label{app:afcl_related}
Classical asynchronous FL primarily addresses delayed or stale model updates
and asynchronous server aggregation \citep{fedbuff}. In contrast,
Asynchronous Federated Continual Learning (AFCL) considers differences in
clients' continual task progression. FedSpace~\citep{fedspace} studies clients
receiving tasks in different orders and time slots, using prototype aggregation
and representation regularization to preserve knowledge across clients.
C$^2$-AFCL~\citep{li2026c2afcl} considers asynchronous task arrival associated
with user behavior and system latency, mitigating cross-task interference
through orthogonal calibration. RC-FCL~\citep{su2026rcfcl} addresses concept
shifts occurring at different times across clients, while
FedProK~\citep{fedprok} investigates heterogeneous class knowledge
across clients during incremental learning.

Temporal heterogeneity and AFCL both involve clients occupying different
learning states during global aggregation, but the sources of misalignment
differ. AFCL primarily considers asynchronous task arrivals or client-specific
task orders, whereas temporal heterogeneity arises from heterogeneous task
workloads under computational and communication constraints. Even with a
shared task sequence and synchronized communication, clients require different
numbers of rounds to process their local tasks, causing their learning states
to diverge over time. Consequently, updates from earlier and later task states
are aggregated together, introducing aggregation bias and cumulative global
knowledge drift.

\subsubsection{Related Work of Gradient Projection and Data-Free Replay}
\label{app:projection_datafree}
\textbf{ETF anchoring versus gradient projection.} Gradient-projection methods, such as GPM~\citep{gpm} and FOT~\citep{fot}, mitigate forgetting by identifying subspaces associated with previous tasks and constraining subsequent parameter updates to their orthogonal complements. In contrast, TARDIS operates in the representation space, aligning class features with globally shared ETF anchors without directly restricting parameter updates. While FOT constructs historical subspaces to protect previous tasks, TARDIS progressively expands a common class geometry as clients reach new tasks at different rounds. This allows clients at different learning stages to optimize toward coordinated class anchors without requiring synchronized task transitions. The two approaches therefore address forgetting through different mechanisms and could potentially be combined.

\textbf{Role of model inversion.} Data-free knowledge transfer has been explored in federated continual learning, including TARGET~\citep{target} and LANDER~\citep{lander}, the latter employing label-text embeddings as semantic anchors for feature learning and sample generation. TARDIS does not introduce a new model inversion technique. Instead, TARDIS$_{\mathrm{DF}}$ provides an optional extension for settings where historical exemplars cannot be retained. Client-local inversion generates old-class samples for ETF alignment and representation distillation, while the underlying geometric anchoring framework remains unchanged. The primary contribution of TARDIS is thus the coordination of class representations across temporally heterogeneous clients, independently of the replay mechanism.

\subsubsection{Geometric Feasibility and Scalability of ETF Anchoring}
An exact simplex ETF with $K$ class vertices exists when $K\leq d+1$, while our construction in Eq.~\ref{eq:etf} requires $K\leq d$ due to its orthonormal basis. This condition holds across all benchmarks, where the feature dimension is $d=512$ and the maximum number of classes is $K=200$. For larger class spaces, TARDIS could be extended by introducing a higher-dimensional projection head or replacing the exact ETF with approximately well-separated hyperspherical prototypes \citep{mettes2019hyperspherical}, consistent with generalized neural collapse beyond the simplex regime \citep{jiang2023generalized}. Both approaches could preserve globally coordinated class anchors, while evaluating their effectiveness under progressive expansion and temporal
heterogeneity remains an important direction for future work.

\subsection{Additional Ablation Studies}
\subsubsection{Comparison with Asynchronous FCL under Temporal Heterogeneity}
\label{app:fedspace}
We compare TARDIS with FedSpace~\citep{fedspace}, the method proposed for asynchronous FCL (see Appendix~\ref{app:afcl_related}), under temporal heterogeneity. FedSpace is run in our framework with its official hyperparameters and uses the same backbone, data partition, round budgets, and evaluation protocol as TARDIS, trained from scratch like all other methods. Table~\ref{tab:fedspace} shows that TARDIS achieves higher accuracy and lower forgetting than FedSpace on all four benchmarks. The per-task results of FedSpace show that it learns the latest task well, reaching 98.60\% Task-IL on the last task of Split-EMNIST and 67.40\% on the last task of Split-TinyImageNet, while all earlier tasks' performance drops significantly. FedSpace retains old classes through global prototypes built from the classes that clients are currently training. In AFCL, random task orders keep every class active on some client, so these prototypes cover the old classes. Under TH, all clients eventually finish a task, its classes drop out of the global prototypes, and their classifier is no longer trained. In TARDIS, old-class features are aligned with fixed ETF anchors shared by all clients and constrained by feature distillation, so a task is retained after no client trains it anymore.

\begin{table*}[h]
\centering
\small
\setlength{\tabcolsep}{6pt}
\renewcommand{\arraystretch}{1.35}
\caption{Comparison with FedSpace~\citep{fedspace}, the method proposed for asynchronous FCL, when applied under temporal heterogeneity. Results are mean $\pm$ std over three independent runs, with each cell reporting accuracy (Acc, \%, top) and \textcolor{black!55}{\textbf{forgetting}} (F, \%, bottom). \textbf{Bold} indicates the better accuracy per column.}
\label{tab:fedspace}
\resizebox{0.95\textwidth}{!}{%
\begin{tabular}{l cc cc cc cc}
\toprule
\multirow{2}{*}{\textbf{Method}} & \multicolumn{2}{c}{\textbf{Split-CIFAR-10}} & \multicolumn{2}{c}{\textbf{Split-CIFAR-100}} & \multicolumn{2}{c}{\textbf{Split-EMNIST}} & \multicolumn{2}{c}{\textbf{Split-TinyImageNet}} \\
\cmidrule(lr){2-3} \cmidrule(lr){4-5} \cmidrule(lr){6-7} \cmidrule(lr){8-9}
 & Task-IL & Class-IL & Task-IL & Class-IL & Task-IL & Class-IL & Task-IL & Class-IL \\
\midrule
\baseline{FedSpace}{CVPRW, 2023} & \metricpair{68.23}{0.95}{7.98}{1.00} & \metricpair{29.35}{2.50}{31.67}{0.63} & \metricpair{35.11}{1.56}{49.40}{1.45} & \metricpair{14.01}{1.12}{60.44}{2.19} & \metricpair{54.20}{1.74}{34.39}{2.76} & \metricpair{20.01}{0.77}{57.74}{1.60} & \metricpair{15.76}{0.15}{56.63}{0.20} & \metricpair{7.88}{0.16}{66.26}{0.33} \\
\addlinespace
\textbf{TARDIS} & \metricpair{\textbf{93.79}}{0.28}{0.46}{0.20} & \metricpair{\textbf{65.61}}{0.56}{13.52}{0.87} & \metricpair{\textbf{76.06}}{0.16}{4.00}{0.30} & \metricpair{\textbf{38.83}}{0.54}{10.91}{0.48} & \metricpair{\textbf{97.96}}{0.01}{0.32}{0.05} & \metricpair{\textbf{85.62}}{0.63}{5.61}{1.22} & \metricpair{\textbf{42.68}}{0.70}{6.41}{0.55} & \metricpair{\textbf{18.76}}{1.10}{5.13}{1.24} \\
\bottomrule
\end{tabular}}
\end{table*}

\subsubsection{Effect of Teacher Drift on the Inversion Generator}
\label{app:gen_source}
In TARDIS\textsubscript{DF}, the generator is re-trained at every task boundary by inverting the current local model, which may already have drifted on old classes. To examine whether this drift carries over to the replayed samples and harms old tasks, we compare the default \emph{re-inverted} generator with a \emph{frozen} variant, in which each old task is replayed from the generator inverted right after that task was learned and kept fixed afterwards, so that later teachers never influence its samples. All other settings are identical. As shown in Table~\ref{tab:gen_source}, the re-inverted generator performs on par with or better than the frozen one on all benchmarks, with clear gains on Split-CIFAR-10 and Split-TinyImageNet. Re-inverted samples stay consistent with the network being trained, and their alignment to fixed ETF anchors corrects the deviation they inherit from the teacher, whereas frozen generators were inverted against an earlier network and gradually lose this consistency.

\begin{table}[h]
\centering
\small
\setlength{\tabcolsep}{5pt}
\renewcommand{\arraystretch}{1.2}
\caption{Effect of generator re-inversion in TARDIS\textsubscript{DF}.
Frozen and re-inverted (default) generators are compared using a single run. Results report accuracy (Acc, \%) and forgetting (F, \%);
bold indicates higher accuracy.}
\label{tab:gen_source}
\begin{tabular}{ll cc cc}
\toprule
\multirow{2}{*}{\textbf{Benchmark}} & \multirow{2}{*}{\textbf{Generator}} & \multicolumn{2}{c}{\textbf{Task-IL}} & \multicolumn{2}{c}{\textbf{Class-IL}} \\
\cmidrule(lr){3-4} \cmidrule(lr){5-6}
 & & Acc & F & Acc & F \\
\midrule
\multirow{2}{*}{Split-CIFAR-10}     & Frozen      & 91.43          & 3.11  & 44.62          & 35.25 \\
                                    & Re-inverted & \textbf{92.66} & 1.74  & \textbf{49.95} & 8.27  \\
\midrule
\multirow{2}{*}{Split-CIFAR-100}    & Frozen      & 76.70          & 5.33  & \textbf{33.54} & 24.27 \\
                                    & Re-inverted & \textbf{78.15} & 6.02  & 33.42          & 23.65 \\
\midrule
\multirow{2}{*}{Split-EMNIST}       & Frozen      & \textbf{97.89} & 0.25  & 71.66          & 16.57 \\
                                    & Re-inverted & 97.67          & 0.30  & \textbf{73.14} & 12.38 \\
\midrule
\multirow{2}{*}{Split-TinyImageNet} & Frozen      & 36.88          & 6.57  & 11.80          & 10.42 \\
                                    & Re-inverted & \textbf{48.92} & 11.17 & \textbf{19.02} & 15.73 \\
\bottomrule
\end{tabular}
\vspace{-3mm}
\end{table}

\subsubsection{Robustness to the Degree of Temporal Heterogeneity}
\label{app:th_alpha}
We extend Table~\ref{tab:robust-th} in Section~\ref{sec:ablation}
to all four benchmarks, examining TARDIS under varying degrees of temporal
heterogeneity. As shown in Table~\ref{tab:th_alpha}, performance remains
largely stable as workload imbalance increases, with a more noticeable
decline in Class-IL accuracy on Split-CIFAR10. Forgetting exhibits no
consistent increase under stronger heterogeneity, demonstrating robust
knowledge retention despite greater disparities in client task progression.

\begin{table*}[h]
\centering
\small
\setlength{\tabcolsep}{6pt}
\renewcommand{\arraystretch}{1.35}
\caption{Robustness of TARDIS to the degree of temporal heterogeneity on all four benchmarks. A smaller Dirichlet concentration $\alpha$ yields more unequal local workloads and therefore stronger temporal heterogeneity. Results are mean $\pm$ std over three independent runs, with each cell reporting accuracy (Acc, \%, top) and \textcolor{black!55}{\textbf{forgetting}} (F, \%, bottom).}
\label{tab:th_alpha}
\resizebox{0.95\textwidth}{!}{%
\begin{tabular}{l cc cc cc cc}
\toprule
\multirow{2}{*}{\textbf{Heterogeneity}} & \multicolumn{2}{c}{\textbf{Split-CIFAR-10}} & \multicolumn{2}{c}{\textbf{Split-CIFAR-100}} & \multicolumn{2}{c}{\textbf{Split-EMNIST}} & \multicolumn{2}{c}{\textbf{Split-TinyImageNet}} \\
\cmidrule(lr){2-3} \cmidrule(lr){4-5} \cmidrule(lr){6-7} \cmidrule(lr){8-9}
 & Task-IL & Class-IL & Task-IL & Class-IL & Task-IL & Class-IL & Task-IL & Class-IL \\
\midrule
$\alpha = 0.7$ & \metricpair{94.92}{0.21}{0.71}{0.16} & \metricpair{69.85}{0.20}{9.99}{0.23} & \metricpair{76.61}{0.61}{3.23}{0.06} & \metricpair{38.45}{0.31}{11.92}{0.54} & \metricpair{97.41}{0.16}{0.94}{0.07} & \metricpair{84.70}{0.22}{9.51}{0.40} & \metricpair{42.91}{0.60}{8.06}{0.29} & \metricpair{19.83}{0.18}{8.57}{0.49} \\
\addlinespace
$\alpha = 0.5$ & \metricpair{93.79}{0.28}{0.46}{0.20} & \metricpair{65.61}{0.56}{13.52}{0.87} & \metricpair{76.06}{0.16}{4.00}{0.30} & \metricpair{38.83}{0.54}{10.91}{0.48} & \metricpair{97.96}{0.01}{0.32}{0.05} & \metricpair{85.62}{0.63}{5.61}{1.22} & \metricpair{42.68}{0.70}{6.41}{0.55} & \metricpair{18.76}{1.10}{5.13}{1.24} \\
\addlinespace
$\alpha = 0.3$ & \metricpair{93.25}{0.12}{0.43}{0.10} & \metricpair{61.80}{0.49}{12.05}{0.74} & \metricpair{73.66}{0.48}{4.90}{0.23} & \metricpair{37.71}{0.42}{10.84}{0.23} & \metricpair{97.80}{0.15}{0.35}{0.02} & \metricpair{84.84}{0.15}{4.92}{0.17} & \metricpair{40.68}{0.53}{7.14}{0.65} & \metricpair{18.38}{0.35}{8.96}{0.74} \\
\bottomrule
\end{tabular}}
\end{table*}

\subsubsection{Ablation of TARDIS Components}
Table~\ref{tab:ablation-components} evaluates the contribution of each
TARDIS component through incremental additions to FedAvg. Replay substantially improves accuracy and reduces forgetting, with distillation providing further gains on most benchmarks.
Adding ETF anchoring leads to the largest improvements in Class-IL accuracy,
particularly on Split-CIFAR10 and Split-EMNIST. Composite-weighted aggregation
provides additional gains in Class-IL accuracy across all four benchmarks,
although its effect on forgetting is less consistent.

\begin{table*}[h]
\centering
\caption{Component ablation of TARDIS on four benchmarks, adding one component at a time to FedAvg. Components denote: \circled{1} replay buffer; \circled{2} feature distillation; \circled{3} ETF anchoring (ETF classifier and alignment); \circled{4} composite aggregation. Each cell reports accuracy (\%, top) and \textcolor{black!55}{\textbf{forgetting}} (\%, bottom). \textbf{Bold} indicates the best accuracy per column.}
\label{tab:ablation-components}
\resizebox{0.95\textwidth}{!}{%
    \renewcommand{\arraystretch}{1.3}
    \begin{tabular}{l|cccc|cc|cc|cc|cc}
    \toprule
    \multirow{2}{*}{\textbf{Method}} &
    \multirow{2}{*}{\textbf{\circled{1}}} &
    \multirow{2}{*}{\textbf{\circled{2}}} &
    \multirow{2}{*}{\textbf{\circled{3}}} &
    \multirow{2}{*}{\textbf{\circled{4}}} &
    \multicolumn{2}{c|}{\textbf{Split-CIFAR-10}} &
    \multicolumn{2}{c|}{\textbf{Split-CIFAR-100}} &
    \multicolumn{2}{c|}{\textbf{Split-EMNIST}} &
    \multicolumn{2}{c}{\textbf{Split-TinyImageNet}} \\
    \cmidrule(lr){6-7}
    \cmidrule(lr){8-9}
    \cmidrule(lr){10-11}
    \cmidrule(lr){12-13}
    & & & & &
    Task-IL & Class-IL &
    Task-IL & Class-IL &
    Task-IL & Class-IL &
    Task-IL & Class-IL \\
    \midrule
    FedAvg &
    \xmark & \xmark & \xmark & \xmark &
    \accf{82.18}{11.20} & \accf{39.77}{22.95} & \accf{60.98}{28.60} & \accf{20.69}{43.40} &
    \accf{82.50}{17.43} & \accf{29.31}{66.14} & \accf{25.42}{47.49} & \accf{9.90}{49.97} \\
    \midrule
    + Replay &
    \cmark & \xmark & \xmark & \xmark &
    \accf{90.53}{0.91} & \accf{54.88}{7.89} & \accf{72.37}{4.52} & \accf{32.81}{16.36} &
    \accf{97.67}{0.43} & \accf{62.21}{19.44} & \accf{33.89}{24.42} & \accf{15.17}{20.07} \\
    \midrule
    + Distillation &
    \cmark & \cmark & \xmark & \xmark &
    \accf{\textbf{94.94}}{0.44} & \accf{52.74}{6.44} & \accf{72.64}{3.91} & \accf{34.98}{15.64} &
    \accf{97.56}{0.43} & \accf{64.81}{4.59} & \accf{34.45}{14.91} & \accf{15.64}{18.23} \\
    \midrule
    + ETF anchoring &
    \cmark & \cmark & \cmark & \xmark &
    \accf{94.66}{0.11} & \accf{64.80}{6.85} & \accf{75.37}{4.42} & \accf{38.49}{13.67} &
    \accf{\textbf{97.96}}{0.25} & \accf{85.13}{8.17} & \accf{38.82}{10.58} & \accf{18.34}{17.67} \\
    \midrule
    \textbf{TARDIS} &
    \cmark & \cmark & \cmark & \cmark &
    \accf{94.51}{0.22} & \accf{\textbf{66.04}}{5.26} & \accf{\textbf{76.19}}{4.04} & \accf{\textbf{39.26}}{11.23} &
    \accf{97.94}{0.28} & \accf{\textbf{86.05}}{6.21} & \accf{\textbf{42.19}}{10.62} & \accf{\textbf{19.10}}{17.33} \\
    \bottomrule
    \end{tabular}
}

\end{table*}

\subsubsection{Effect of Temporal Misalignment under Synchronous FL}
\label{app:fedavg-th}
We first compare FedAvg with synchronized task transitions (Sync)
and workload-induced temporal heterogeneity (TH), using the same
Dirichlet concentration $\alpha=0.5$.

\begin{table*}[h]
\centering
\small
\setlength{\tabcolsep}{5pt}
\renewcommand{\arraystretch}{1.3}
\caption{FedAvg under synchronized (Sync) and temporally heterogeneous
(TH) task progression at $\alpha=0.5$. Each cell reports accuracy
(Acc, \%, top) and forgetting (F, \%, bottom) from a single run
(seed 0). The final row shows the relative accuracy decrease under TH.}
\label{tab:fedavg-sync-th}

\resizebox{\textwidth}{!}{%
\begin{tabular}{@{}l cc cc cc cc@{}}
\toprule
\multirow{2}{*}{\textbf{Task Progression}}
& \multicolumn{2}{c}{\textbf{Split-CIFAR10}}
& \multicolumn{2}{c}{\textbf{Split-CIFAR100}}
& \multicolumn{2}{c}{\textbf{Split-EMNIST}}
& \multicolumn{2}{c}{\textbf{Split-TinyImageNet}} \\
\cmidrule(lr){2-3}
\cmidrule(lr){4-5}
\cmidrule(lr){6-7}
\cmidrule(lr){8-9}
& Task-IL & Class-IL
& Task-IL & Class-IL
& Task-IL & Class-IL
& Task-IL & Class-IL \\
\midrule

Synchronized (Sync)
& \accf{84.40}{8.75}
& \accf{31.51}{24.57}
& \accf{64.19}{21.88}
& \accf{20.65}{37.40}
& \accf{85.77}{11.97}
& \accf{28.54}{51.91}
& \accf{27.35}{39.97}
& \accf{9.45}{40.65} \\

\addlinespace[3pt]

Temporal Heterogeneity (TH)
& \accf{68.02}{33.58}
& \accf{24.67}{84.42}
& \accf{40.50}{40.63}
& \accf{12.21}{60.06}
& \accf{43.98}{53.64}
& \accf{15.77}{91.62}
& \accf{20.33}{48.86}
& \accf{7.84}{48.09} \\

\midrule
\textbf{$\Delta$ Performance}
& \textcolor{red!75!black}{$\downarrow 19.41\%$}
& \textcolor{red!75!black}{$\downarrow 21.71\%$}
& \textcolor{red!75!black}{$\downarrow 36.91\%$}
& \textcolor{red!75!black}{$\downarrow 40.87\%$}
& \textcolor{red!75!black}{$\downarrow 48.72\%$}
& \textcolor{red!75!black}{$\downarrow 44.74\%$}
& \textcolor{red!75!black}{$\downarrow 25.67\%$}
& \textcolor{red!75!black}{$\downarrow 17.04\%$} \\
\bottomrule
\end{tabular}%
}
\vspace{-3mm}
\end{table*}

\begin{table*}[h]
\centering
\small
\setlength{\tabcolsep}{5pt}
\renewcommand{\arraystretch}{1.3}
\caption{FedAvg performance under varying workload heterogeneity
with temporally misaligned task progression.
Smaller Dirichlet concentration $\alpha$ induces greater workload
imbalance. Each cell reports accuracy (Acc, \%, top) and
\textcolor{black!55}{forgetting (F, \%, bottom)}}
from a single run (seed 0).
\label{tab:fedavg-th-alpha}

\resizebox{\textwidth}{!}{%
\begin{tabular}{@{}l cc cc cc cc@{}}
\toprule
\multirow{2}{*}{\textbf{Dirichlet $\boldsymbol{\alpha}$}}
& \multicolumn{2}{c}{\textbf{Split-CIFAR10}}
& \multicolumn{2}{c}{\textbf{Split-CIFAR100}}
& \multicolumn{2}{c}{\textbf{Split-EMNIST}}
& \multicolumn{2}{c}{\textbf{Split-TinyImageNet}} \\
\cmidrule(lr){2-3}
\cmidrule(lr){4-5}
\cmidrule(lr){6-7}
\cmidrule(lr){8-9}
& Task-IL & Class-IL
& Task-IL & Class-IL
& Task-IL & Class-IL
& Task-IL & Class-IL \\
\midrule

$\alpha=0.7$
& \accf{73.45}{28.59}
& \accf{23.70}{73.81}
& \accf{40.37}{42.52}
& \accf{13.79}{58.46}
& \accf{44.15}{52.51}
& \accf{13.61}{94.85}
& \accf{23.81}{47.49}
& \accf{9.55}{49.09} \\

\addlinespace[3pt]

$\alpha=0.5$
& \accf{68.02}{33.58}
& \accf{24.67}{84.42}
& \accf{40.50}{40.63}
& \accf{12.21}{60.06}
& \accf{43.98}{53.64}
& \accf{15.77}{91.62}
& \accf{20.33}{48.86}
& \accf{7.84}{48.09} \\

\addlinespace[3pt]

$\alpha=0.3$
& \accf{71.78}{16.33}
& \accf{21.08}{67.90}
& \accf{36.86}{37.13}
& \accf{9.70}{54.58}
& \accf{40.23}{64.53}
& \accf{12.81}{94.19}
& \accf{19.15}{45.53}
& \accf{7.86}{37.14} \\
\bottomrule
\end{tabular}%
}
\vspace{-5mm}
\end{table*}

Table~\ref{tab:fedavg-sync-th} shows that FedAvg achieves higher
accuracy and generally lower forgetting under synchronized task
progression than under temporal heterogeneity. We further extend this
analysis to an ablation of different level of heterogeneity. Table~\ref{tab:fedavg-th-alpha} shows that FedAvg remains vulnerable to forgetting across different workload distributions,
although performance does not degrade monotonically with increasing
heterogeneity. These results illustrate the challenges associated
with heterogeneous client progression in conventional FCL training.

\subsubsection{Comparison with Progressive Neural Collapse}
\label{app:pronc}
We compare TARDIS with a federated adaptation of ProNC~\citep{wang2025pronc}, where
clients apply ProNC locally and their models are aggregated using
FedAvg. As shown in Table~\ref{tab:pronc_comparison}, TARDIS
achieves higher accuracy and lower forgetting across all four
benchmarks, with particularly large gains under Class-IL.

\begin{table*}[h]
\centering
\small
\setlength{\tabcolsep}{6pt}
\renewcommand{\arraystretch}{1.35}
\caption{Comparison with federated ProNC under temporal
heterogeneity. ProNC is applied locally with FedAvg aggregation.
Results are mean $\pm$ std over three runs. Each cell reports
accuracy (Acc, \%, top) and forgetting (F, \%, bottom).
\textbf{Bold} indicates higher accuracy or lower forgetting.}
\label{tab:pronc_comparison}
\resizebox{0.95\textwidth}{!}{%
\begin{tabular}{l cc cc cc cc}
\toprule
\multirow{2}{*}{\textbf{Method}}
& \multicolumn{2}{c}{\textbf{Split-CIFAR-10}}
& \multicolumn{2}{c}{\textbf{Split-CIFAR-100}}
& \multicolumn{2}{c}{\textbf{Split-EMNIST}}
& \multicolumn{2}{c}{\textbf{Split-TinyImageNet}} \\
\cmidrule(lr){2-3}
\cmidrule(lr){4-5}
\cmidrule(lr){6-7}
\cmidrule(lr){8-9}
& Task-IL & Class-IL
& Task-IL & Class-IL
& Task-IL & Class-IL
& Task-IL & Class-IL \\
\midrule

FedAvg + ProNC
& \metricpair{90.47}{0.61}{3.66}{0.20}
& \metricpair{27.11}{0.81}{17.39}{0.73}
& \metricpair{68.46}{0.74}{14.43}{0.47}
& \metricpair{22.64}{0.48}{36.99}{1.38}
& \metricpair{95.94}{0.19}{1.26}{0.18}
& \metricpair{61.92}{0.49}{32.11}{0.25}
& \metricpair{31.40}{0.46}{30.00}{0.66}
& \metricpair{11.41}{0.30}{37.30}{1.08} \\

\addlinespace
\textbf{TARDIS}
& \metricpair{\textbf{93.79}}{0.28}{\textbf{0.46}}{0.20}
& \metricpair{\textbf{65.61}}{0.56}{\textbf{13.52}}{0.87}
& \metricpair{\textbf{76.06}}{0.16}{\textbf{4.00}}{0.30}
& \metricpair{\textbf{38.83}}{0.54}{\textbf{10.91}}{0.48}
& \metricpair{\textbf{97.96}}{0.01}{\textbf{0.32}}{0.05}
& \metricpair{\textbf{85.62}}{0.63}{\textbf{5.61}}{1.22}
& \metricpair{\textbf{42.68}}{0.70}{\textbf{6.41}}{0.55}
& \metricpair{\textbf{18.76}}{1.10}{\textbf{5.13}}{1.24} \\
\bottomrule
\end{tabular}%
}
\vspace{-7mm}
\end{table*}

\subsubsection{Task-pair geometric consistency.}
\begin{figure}[h]
\centering
\begin{subfigure}[b]{0.95\textwidth}
  \centering
  \includegraphics[width=\linewidth]{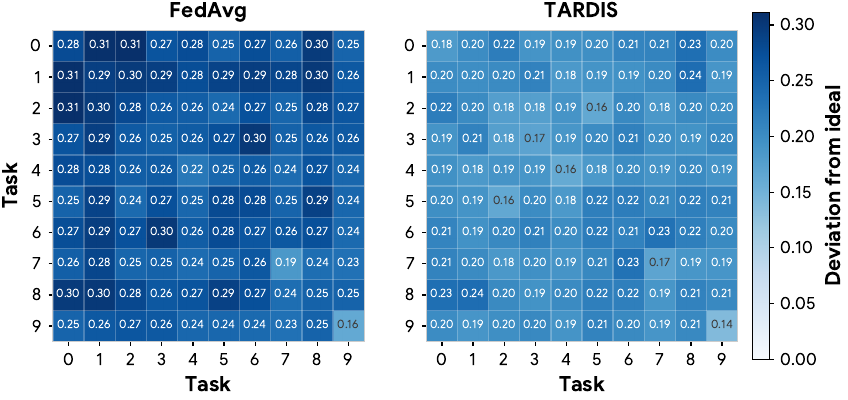}
  \caption{Split-CIFAR100}
  \label{fig:heatmap_cifar100}
\end{subfigure}
\hfill
\begin{subfigure}[b]{0.95\textwidth}
  \centering
  \includegraphics[width=\linewidth]{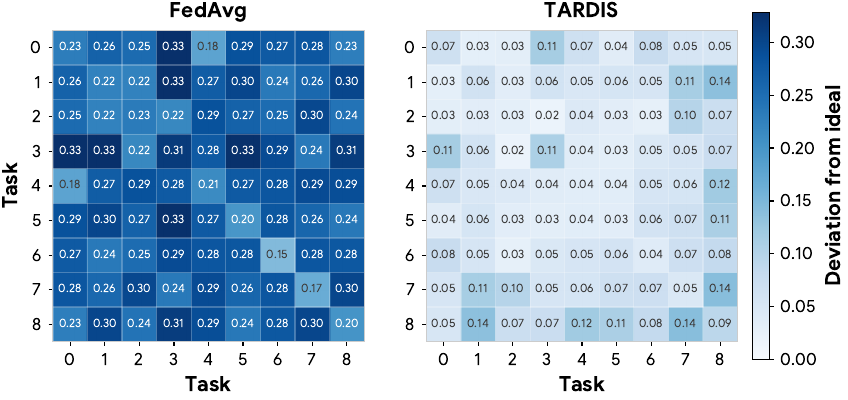}
  \caption{Split-EMNIST}
  \label{fig:heatmap_emnist}
\end{subfigure}
\caption{Task-pair decomposition of the deviation from the simplex ETF.
Cell $(i,j)$ averages
$|\cos(\boldsymbol{\mu}_c,\boldsymbol{\mu}_{c'})+1/(K{-}1)|$
for class pairs from tasks $i$ and $j$; lower is better. Diagonal cells measure
within-task geometry and off-diagonal cells measure cross-task geometry.}
\label{fig:heatmap}
\end{figure}

Figure~\ref{fig:heatmap} localizes the aggregate deviation in
Figure~\ref{fig:geoconsis} according to the tasks from which each class pair
originates. FedAvg exhibits substantial geometric distortion across both
within-task and cross-task pairs, whereas TARDIS remains consistently close to
the target ETF geometry throughout the task matrix. This shows that the
geometric consistency of TARDIS is maintained across the continual task
sequence rather than being concentrated on particular tasks.

\subsubsection{Ablation on Composite-Weighted Aggregation}
Table~\ref{tab:ablation_agg} evaluates the contribution of the
composite-weighted aggregation described in
Appendix~\ref{app:composite-aggregation}. Replacing it with uniform averaging
leads to only modest changes in accuracy on most benchmarks, indicating that
the shared ETF geometry remains the primary source of performance gains.
Nevertheless, composite weighting consistently reduces forgetting across all
datasets and both evaluation protocols, with larger improvements under the more
challenging settings. This suggests that weighting clients by task proximity,
local progress, and data support mainly improves the stability of global
knowledge aggregation under temporal heterogeneity.

\begin{table}[h]
\centering
\small
\setlength{\tabcolsep}{5pt}
\renewcommand{\arraystretch}{1.2}
\caption{Effect of composite-weighted aggregation. \emph{Uniform} replaces
$w_i \propto p_i s_i c_i$ with an unweighted mean over contributing clients,
leaving the shared ETF and the task-partitioned head unchanged. Each cell
reports accuracy (Acc, \%, top) and \textcolor{black!55}{forgetting (F, \%,
bottom)} over three runs.}
\label{tab:ablation_agg}
\resizebox{\textwidth}{!}{%
\begin{tabular}{@{}l cc cc cc cc@{}}
\toprule
\multirow{2}{*}{\textbf{Protocol}}
& \multicolumn{2}{c}{\textbf{Split-CIFAR-10}}
& \multicolumn{2}{c}{\textbf{Split-CIFAR-100}}
& \multicolumn{2}{c}{\textbf{Split-EMNIST}}
& \multicolumn{2}{c}{\textbf{Split-TinyImageNet}} \\
\cmidrule(lr){2-3}\cmidrule(lr){4-5}\cmidrule(lr){6-7}\cmidrule(lr){8-9}
 & Uniform & Composite & Uniform & Composite & Uniform & Composite & Uniform & Composite \\
\midrule
Task-IL
 & \metricpair{92.91}{0.15}{0.99}{0.17}
 & \metricpair{\textbf{93.79}}{0.28}{0.46}{0.20}
 & \metricpair{75.24}{0.37}{4.90}{0.57}
 & \metricpair{\textbf{76.06}}{0.16}{4.00}{0.30}
 & \metricpair{97.65}{0.02}{0.52}{0.02}
 & \metricpair{\textbf{97.96}}{0.01}{0.32}{0.05}
 & \metricpair{38.54}{0.40}{14.38}{0.10}
 & \metricpair{\textbf{42.68}}{0.70}{6.41}{0.55} \\
\addlinespace[2pt]
Class-IL
 & \metricpair{64.66}{0.28}{13.80}{0.44}
 & \metricpair{\textbf{65.61}}{0.56}{13.52}{0.87}
 & \metricpair{37.85}{0.81}{13.14}{0.60}
 & \metricpair{\textbf{38.83}}{0.54}{10.91}{0.48}
 & \metricpair{84.98}{0.23}{9.12}{0.27}
 & \metricpair{\textbf{85.62}}{0.63}{5.61}{1.22}
 & \metricpair{16.85}{0.21}{12.28}{0.15}
 & \metricpair{\textbf{18.76}}{1.10}{5.13}{1.24} \\
\bottomrule
\end{tabular}}
\end{table}

\subsubsection{Ablation on ETF Initialization and Expansion}
\label{app:etf-expand}
Table~\ref{tab:ablation_etf} examines both the initialization and expansion
strategy of the global ETF. A randomly oriented ETF remains competitive,
showing that TARDIS does not critically depend on empirical orientation
recovery. However, recovering the base orientation from federated class means
generally yields stronger accuracy, particularly under Class-IL and on the more
challenging benchmarks. Progressive expansion also performs better overall than
pre-allocating all class vertices, supporting the design of adapting the ETF as
the knowledge space grows. These results support empirical orientation recovery and progressive expansion
as the default design. Although random initialization removes the initial
aggregation overhead, Appendix~\ref{app:ablation_base_ratio} further shows that
the empirical orientation itself can be recovered reliably from only a small
fraction of clients.

\begin{table}[h]
\centering
\small
\setlength{\tabcolsep}{5pt}
\renewcommand{\arraystretch}{1.2}
\caption{ETF initialization and expansion. \emph{Base orientation} is either a
random orthogonal basis or estimated from the base task's federated class means
(Eq.~\ref{eq:base-orientation}); \emph{frame} is either pre-allocated over all
classes before training or progressively extended as each task arrives. The
last row is TARDIS's default configuration. Each cell reports accuracy (Acc,
\%, top) and \textcolor{black!55}{forgetting (F, \%, bottom)} over
three runs.}
\label{tab:ablation_etf}
\resizebox{\textwidth}{!}{%
\begin{tabular}{@{}ll cc cc cc cc@{}}
\toprule
\multirow{2}{*}{\textbf{Base orientation}} & \multirow{2}{*}{\textbf{Frame}}
& \multicolumn{2}{c}{\textbf{Split-CIFAR-10}}
& \multicolumn{2}{c}{\textbf{Split-CIFAR-100}}
& \multicolumn{2}{c}{\textbf{Split-EMNIST}}
& \multicolumn{2}{c}{\textbf{Split-TinyImageNet}} \\
\cmidrule(lr){3-4}\cmidrule(lr){5-6}\cmidrule(lr){7-8}\cmidrule(lr){9-10}
 & & Task-IL & Class-IL & Task-IL & Class-IL & Task-IL & Class-IL & Task-IL & Class-IL \\
\midrule
Random & Pre-allocated
 & \metricpair{92.35}{0.50}{0.44}{0.14}
 & \metricpair{53.20}{1.41}{4.18}{0.87}
 & \metricpair{74.13}{0.77}{4.80}{0.24}
 & \metricpair{35.38}{0.20}{13.76}{0.42}
 & \metricpair{97.19}{0.39}{0.45}{0.15}
 & \metricpair{85.02}{0.75}{5.92}{0.96}
 & \metricpair{38.92}{0.55}{14.15}{0.45}
 & \metricpair{15.36}{0.37}{17.50}{0.27} \\
\addlinespace
Random & Progressive
 & \metricpair{93.10}{0.34}{0.44}{0.14}
 & \metricpair{57.50}{0.35}{6.21}{0.44}
 & \metricpair{\textbf{76.56}}{0.35}{3.63}{0.22}
 & \metricpair{37.75}{0.34}{12.62}{0.26}
 & \metricpair{97.72}{0.14}{0.32}{0.03}
 & \metricpair{85.46}{0.37}{5.99}{0.43}
 & \metricpair{39.16}{0.97}{12.77}{0.67}
 & \metricpair{15.96}{0.64}{15.91}{0.54} \\
\addlinespace
Empirical & Progressive
 & \metricpair{\textbf{93.79}}{0.28}{0.46}{0.20}
 & \metricpair{\textbf{65.61}}{0.56}{13.52}{0.87}
 & \metricpair{76.06}{0.16}{4.00}{0.30}
 & \metricpair{\textbf{38.83}}{0.54}{10.91}{0.48}
 & \metricpair{\textbf{97.96}}{0.01}{0.32}{0.05}
 & \metricpair{\textbf{85.62}}{0.63}{5.61}{1.22}
 & \metricpair{\textbf{42.68}}{0.70}{6.41}{0.55}
 & \metricpair{\textbf{18.76}}{1.10}{5.13}{1.24} \\
\bottomrule
\end{tabular}}
\end{table}

\subsubsection{Ablation on Client Participation for Base Orientation Recovery}
\label{app:ablation_base_ratio}
Table~\ref{tab:ablation_base_ratio} studies how many clients are required to recover the empirical base orientation. Performance remains broadly stable across participation levels, and even a single-client estimate is competitive with the default $50\%$ setting on both benchmarks. Greater participation provides no consistent performance gain, suggesting that a useful base orientation can be recovered from relatively few clients. The default $50\%$ therefore provides a practical balance between robustness and initial synchronization overhead.

\begin{table}[h]
\centering
\small
\setlength{\tabcolsep}{5pt}
\renewcommand{\arraystretch}{1.2}
\caption{Effect of client participation in base-orientation recovery. The
server constructs the base ETF after collecting statistics from the specified
fraction of clients; ``1 client'' requires no cross-client aggregation.
Each cell reports accuracy (Acc, \%, top) and
\textcolor{black!55}{forgetting (F, \%, bottom)} over three runs.
$50\%$ is the default setting of TARDIS.}
\label{tab:ablation_base_ratio}
\resizebox{0.75\textwidth}{!}{%
\begin{tabular}{@{}ll ccccc@{}}
\toprule
\multirow{2}{*}{\textbf{Dataset}} & \multirow{2}{*}{\textbf{Protocol}}
& \multicolumn{5}{c}{\textbf{Base-vertex participation}} \\
\cmidrule(lr){3-7}
 & & 1 client & $30\%$ & $50\%$ (default) & $70\%$ & $100\%$ \\
\midrule
\multirow{2}{*}{CIFAR-100}
 & Task-IL
 & \metricpair{75.47}{0.41}{4.48}{0.16}
 & \metricpair{75.98}{0.41}{3.79}{0.11}
 & \metricpair{76.06}{0.16}{4.00}{0.30}
 & \metricpair{75.66}{0.24}{3.79}{0.34}
 & \metricpair{\textbf{76.18}}{0.70}{3.75}{0.25} \\
 \addlinespace
 & Class-IL
 & \metricpair{37.75}{0.62}{10.85}{0.22}
 & \metricpair{\textbf{38.84}}{0.34}{10.27}{0.32}
 & \metricpair{38.83}{0.54}{10.91}{0.48}
 & \metricpair{38.11}{0.29}{11.75}{1.03}
 & \metricpair{38.40}{0.25}{12.25}{0.32} \\
\cmidrule(l){2-7}
\multirow{2}{*}{EMNIST}
 & Task-IL
 & \metricpair{97.52}{0.15}{0.81}{0.15}
 & \metricpair{97.85}{0.10}{0.39}{0.10}
 & \metricpair{\textbf{97.96}}{0.01}{0.32}{0.05}
 & \metricpair{97.64}{0.11}{0.58}{0.20}
 & \metricpair{96.28}{0.42}{1.32}{0.17} \\
  \addlinespace
 & Class-IL
 & \metricpair{85.46}{0.26}{6.91}{0.44}
 & \metricpair{\textbf{85.72}}{0.69}{6.66}{0.69}
 & \metricpair{85.62}{0.63}{5.61}{1.22}
 & \metricpair{84.82}{0.25}{5.72}{0.75}
 & \metricpair{73.62}{1.67}{3.56}{0.59} \\
\bottomrule
\end{tabular}}
\end{table}

\begin{table}[h]

\centering
\small
\setlength{\tabcolsep}{4pt}
\renewcommand{\arraystretch}{1.15}
\caption{Storage, communication, and runtime cost. ETF storage is the size of the anchor matrix held by the server and each client. Communication is measured per client per round, includes the ETF transmitted to clients, and is unchanged for TARDIS$_{\mathrm{DF}}$, as the generator remains local and is never transmitted. Runtime overhead arises from local generator inversion at task boundaries.}
\label{tab:cost_df}
\begin{tabular}{@{}l c ccc rrr@{}}
\toprule
\multirow{2}{*}{\textbf{Dataset}}
& \textbf{ETF}
& \multicolumn{3}{c}{\textbf{Communication (MiB/round)}}
& \multicolumn{3}{c}{\textbf{Walltime}} \\
\cmidrule(lr){2-2}\cmidrule(lr){3-5}\cmidrule(lr){6-8}
& (MiB)
& Uplink & Downlink & Total
& TARDIS & TARDIS$_{\mathrm{DF}}$ & Overhead \\
\midrule
Split-CIFAR-10
& 0.02
& 42.66 & 42.67 & 85.34
& 01:02:03 & 01:21:22 & $+31.1\%$ \\
Split-CIFAR-100
& 0.20
& 42.84 & 42.95 & 85.78
& 02:22:49 & 02:46:50 & $+16.8\%$ \\
Split-EMNIST
& 0.09
& 42.73 & 42.78 & 85.51
& 04:07:23 & 04:38:21 & $+12.5\%$ \\
Split-TinyImageNet
& 0.39
& 43.03 & 43.25 & 86.28
& 05:53:17 & 06:58:54 & $+18.6\%$ \\
\bottomrule
\end{tabular}
\end{table}

\subsubsection{Cross-client geometric consistency.}
\vspace{-3mm}
\begin{wrapfigure}{r}{0.5\columnwidth}
\centering
\vspace{-5mm}
\begin{subfigure}[b]{0.48\linewidth}
  \centering
  \includegraphics[width=\linewidth]{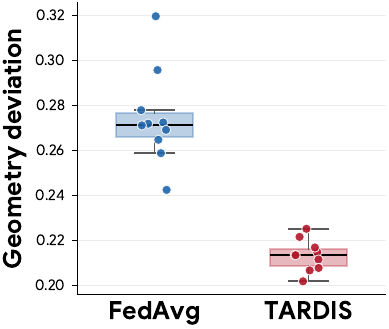}
  \caption{Split-CIFAR100}
\end{subfigure}
\hfill
\begin{subfigure}[b]{0.48\linewidth}
  \centering
  \includegraphics[width=\linewidth]{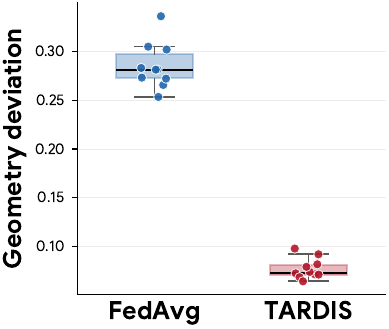}
  \caption{Split-EMNIST}
\end{subfigure}
\vspace{-3mm}
\caption{Cross-client deviation from simplex ETF geometry. Lower values indicate stronger geometric consistency. Points denote clients and boxes show the interquartile range.}
\label{fig:geoconsis}
\end{wrapfigure}

We evaluate whether the shared ETF induces a consistent representation geometry
across clients. For each client, geometric deviation is measured as the mean
absolute difference between pairwise class-mean cosine similarities and the
ideal simplex value $-1/(K-1)$. As shown in Figure~\ref{fig:geoconsis}, TARDIS
substantially reduces both the mean deviation and cross-client dispersion on
Split-CIFAR100 and Split-EMNIST, indicating consistent alignment across
heterogeneous learning states. Figure~\ref{fig:heatmap} further decomposes this
deviation by task pair.
\vspace{-5mm}

\subsubsection{Storage, Communication, and Runtime Overhead}
Table~\ref{tab:cost_df} reports the overhead of TARDIS and its data-free variant. The ETF anchors occupy at most 0.39 MiB, below 1\% of the model, and their per-round transmission to clients is included in the downlink cost. Data-free replay introduces no additional communication, since the generator is trained and kept on each client. Its additional computation increases walltime because of generator inversion at task boundaries, which is the main cost of avoiding stored exemplars. In return, TARDIS$_{\mathrm{DF}}$ removes the need to retain raw historical samples and requires only a lightweight local generator of $6.24$ MiB on average, which preserves the data locality in privacy-sensitive settings.

\subsection{Comprehensive Implementation Details}
\label{app:config}
\subsubsection{Experiment Configurations and Metrics}
\label{app:config_metrics}
\paragraph{Task construction.}
Each benchmark is divided into disjoint-class tasks following label
order: Split-CIFAR-10 contains 5 tasks of 2 classes,
Split-CIFAR-100 contains 10 tasks of 10 classes,
Split-EMNIST contains 9 tasks of 5 classes
(45 classes selected from EMNIST-Balanced using a fixed seed),
and Split-TinyImageNet contains 10 tasks of 20 classes.
For TinyImageNet, we use the official validation set for testing.
All clients follow the same task sequence
$\mathcal{T}=(\tau_0,\ldots,\tau_{T-1})$.

\paragraph{Temporal heterogeneity.}
Under the workload schedule, clients follow the task-specific
round budgets $R_{i,t}$ defined in Eq.~\ref{eq:round-budget}.
All clients begin with $\tau_0$ and communicate synchronously,
but advance to subsequent tasks upon completing their
individual workloads, without waiting for other clients.
Consequently, the server may aggregate updates from clients
occupying different task states.

Under the workload schedule, client $i$ is assigned
\begin{equation}
R_{i,t} =
\max\left(1,
\left\lceil \frac{E_{\mathrm{loc}}n_{i,t}}{B}
\right\rceil\right),
\label{eq:config-round-budget}
\end{equation}
communication rounds for task $\tau_t$, where
$E_{\mathrm{loc}}$ denotes the prescribed number of
local passes over the task data and $B$ is the batch size.
All clients begin with $\tau_0$ and communicate synchronously,
but advance to subsequent tasks upon completing their
individual workloads, without waiting for other clients.
Consequently, the server may aggregate updates from clients
occupying different task states.

\paragraph{Evaluation protocols.}
Task-IL and Class-IL use the same training procedure.
Task-IL restricts predictions to the classes of the
test sample's task, whereas Class-IL evaluates predictions
over all classes encountered up to the evaluation checkpoint.

\paragraph{Metrics.}
Let $a_{k,j}^{P}$ denote the accuracy on task $\tau_j$
after learning task $\tau_k$, under protocol
$P\in\{\mathrm{Task\text{-}IL},\mathrm{Class\text{-}IL}\}$.
We report the final average accuracy
\begin{equation}
A^{P} =
\frac{1}{T}\sum_{j=0}^{T-1}a_{T-1,j}^{P},
\end{equation}
and average forgetting
\begin{equation}
F^{P} =
\frac{1}{T-1}\sum_{j=0}^{T-2}
\max\left(
0,\;
\max_{k=j,\ldots,T-2}a_{k,j}^{P}
-a_{T-1,j}^{P}
\right).
\label{eq:forgetting}
\end{equation}
Higher accuracy and lower forgetting indicate better
performance. Main results are reported as mean $\pm$
standard deviation over three runs. Additional single-run
ablations are identified separately.

\subsubsection{Composite-Weighted Aggregation under Temporal Heterogeneity}
\label{app:composite-aggregation}
In Section \ref{sec: prob-def}, observation I shows that, under temporal heterogeneity, global aggregation may combine updates optimized for different task states. TARDIS addresses this mismatch through \emph{composite-weighted aggregation}, which adjusts each client's contribution according to task proximity, local progress, and data support.

At round $r$, the server aggregates participating client models as
\begin{equation}
\bar{\theta}
= \sum_i w_i \theta_i,
\quad
w_i =
\frac{p_i s_i c_i}
{\sum_j p_j s_j c_j},
\label{eq:composite-weight}
\end{equation}
where $p_i$, $s_i$, and $c_i$ denote the data, task-proximity, and completion weights, respectively.

\textbf{Task proximity.} Let $\tau_{\mathrm{maj}}(r)=\min\!\left(\arg\max_t |{i:\phi_i(r)=t}|\right)$denote the prevailing task at round $r$, with ties resolved toward the earlier task. We set $s_i=\gamma^{|\phi_i(r)-\tau_{\mathrm{maj}}(r)|}$, where $\gamma\in(0,1]$, such that clients farther from the prevailing task receive progressively smaller weights. The tie-breaking rule prevents aggregation from advancing prematurely when comparable client groups remain at different task states.

\textbf{Local progress.} The completion ratio of client $i$ on its current task is
$\rho_i=\bigl(r-\sum_{s<\phi_i(r)}R_{i,s}\bigr)/R_{i,\phi_i(r)}$.
We define $c_i=\varepsilon+(1-\varepsilon)\rho_i$, with $\varepsilon\in(0,1)$, assigning greater influence to updates obtained later in local task progression while retaining a minimum contribution from newly entered clients.

\textbf{Data support.} Following standard federated aggregation, we set $p_i=n_{i,\phi_i(r)}$, weighting each update by the amount of local data supporting its current task. Together, the three factors balance statistical support, optimization maturity, and temporal alignment when aggregating clients at heterogeneous learning states.

\subsubsection{Examples of Local Client Task Schedule under Temporal Heterogeneity}
\label{app:schedule_config}
Tables~\ref{tab:round-budgets-cifar10}--\ref{tab:round-budgets-tinyimagenet} illustrate the client-specific task schedules induced by temporal heterogeneity across the four benchmarks. Under the same Dirichlet partitioning protocol used in the main experiments, variations in local task volumes translate into heterogeneous round budgets $R_{i,t}$, causing clients to progress through tasks at different rates. The resulting schedules exhibit substantial variation both across clients and across tasks, while the overall training horizon is determined by the slowest client, $R=\max_i\sum_t R_{i,t}$.

\begin{table}[h]
\centering
\small
\setlength{\tabcolsep}{8pt}
\renewcommand{\arraystretch}{1.05}
\caption{Per-client round budgets on Split-CIFAR10 ($5$ tasks $\times$ $2$ classes, $N{=}10$ clients, heterogeneity $\mathrm{Dir}(\alpha{=}0.5)$, $E_{\mathrm{loc}}{=}5$, $B{=}128$). Each entry is the number of rounds client $i$ needs for task $\tau_t$. The schedule horizon is the largest client total, $R=275$ rounds.}
\label{tab:round-budgets-cifar10}
\begin{tabular}{l ccccc c}
\toprule
& \multicolumn{5}{c}{\textbf{Task}} & \\
\cmidrule(lr){2-6}
\textbf{Client} & $\tau_0$ & $\tau_1$ & $\tau_2$ & $\tau_3$ & $\tau_4$ & \textbf{Total} \\
\midrule
C00 &  39 &  76 &   5 &   7 &  25 & 152 \\
C01 &  68 &  34 &  10 &  44 &  39 & 195 \\
C02 &  12 &  19 &  22 &  64 &   8 & 125 \\
C03 &  25 &  29 &  40 &   1 &  49 & 144 \\
C04 &  18 &  39 &  86 & 118 &  14 & 275 \\
C05 & 117 &  61 &  57 &  20 &   8 & 263 \\
C06 &  30 &  27 &  40 &  34 &  52 & 183 \\
C07 &  17 &  19 &  69 &  26 &  35 & 166 \\
C08 &  13 &  51 &  41 &  22 &  81 & 208 \\
C09 &  57 &  39 &  24 &  58 &  86 & 264 \\
\midrule
\textbf{max} & 117 & 76 & 86 & 118 & 86 & \textbf{275} \\
\bottomrule
\end{tabular}
\end{table}

\begin{table*}[h]
\centering
\small
\setlength{\tabcolsep}{6pt}
\renewcommand{\arraystretch}{1.05}
\caption{Per-client round budgets on Split-CIFAR100 ($10$ tasks $\times$ $10$
classes, $N{=}10$ clients, heterogeneity $\mathrm{Dir}(\alpha{=}0.5)$,
$E_{\mathrm{loc}}{=}3$, $B{=}32$). Each entry is the number of rounds client $i$ needs for
task $\tau_t$. The schedule horizon is the largest client total, $R=570$ rounds.}
\label{tab:round-budgets-cifar100}
\begin{tabular}{l cccccccccc c}
\toprule
& \multicolumn{10}{c}{\textbf{Task}} & \\
\cmidrule(lr){2-11}
\textbf{Client} & $\tau_0$ & $\tau_1$ & $\tau_2$ & $\tau_3$ & $\tau_4$ & $\tau_5$ & $\tau_6$ & $\tau_7$ & $\tau_8$ & $\tau_9$ & \textbf{Total} \\
\midrule
C00 & 49 & 46 & 37 & 63 & 57 & 43 & 22 & 24 & 38 & 51 & 430 \\
C01 & 91 & 28 & 57 & 59 & 39 & 35 & 44 & 59 & 28 & 47 & 487 \\
C02 & 26 & 46 & 58 & 66 & 39 & 75 & 39 & 40 & 47 & 49 & 485 \\
C03 & 71 & 63 & 18 & 38 & 30 & 39 & 51 & 58 & 34 & 65 & 467 \\
C04 & 36 & 86 & 22 & 73 & 63 & 32 & 50 & 94 & 67 & 47 & 570 \\
C05 & 48 & 69 & 51 & 20 & 37 & 55 & 52 & 60 & 31 & 36 & 459 \\
C06 & 39 & 45 & 67 & 56 & 51 & 57 & 73 & 28 & 31 & 56 & 503 \\
C07 & 43 & 41 & 55 & 40 & 57 & 60 & 66 & 40 & 26 & 22 & 450 \\
C08 & 35 & 36 & 77 & 29 & 65 & 45 & 46 & 48 & 72 & 45 & 498 \\
C09 & 36 & 13 & 33 & 30 & 35 & 33 & 32 & 24 & 99 & 56 & 391 \\
\midrule
\textbf{max} & 91 & 86 & 77 & 73 & 65 & 75 & 73 & 94 & 99 & 65 & \textbf{570} \\
\bottomrule
\end{tabular}
\end{table*}

\begin{table*}[h]
\centering
\small
\setlength{\tabcolsep}{6pt}
\renewcommand{\arraystretch}{1.05}
\caption{Per-client round budgets on Split-EMNIST ($9$ tasks $\times$ $5$
classes, $N{=}10$ clients, heterogeneity $\mathrm{Dir}(\alpha{=}0.5)$,
$E_{\mathrm{loc}}{=}5$, $B{=}128$). Each entry is the number of rounds client $i$ needs for
task $\tau_t$. The schedule horizon is the largest client total, $R=525$ rounds.}
\label{tab:round-budgets-emnist}
\begin{tabular}{l ccccccccc c}
\toprule
& \multicolumn{9}{c}{\textbf{Task}} & \\
\cmidrule(lr){2-10}
\textbf{Client} & $\tau_0$ & $\tau_1$ & $\tau_2$ & $\tau_3$ & $\tau_4$ & $\tau_5$ & $\tau_6$ & $\tau_7$ & $\tau_8$ & \textbf{Total} \\
\midrule
C00 &  21 & 14 &  27 & 24 & 57 & 19 & 79 & 57 &  68 & 366 \\
C01 &  69 & 86 &  27 & 30 & 21 & 85 & 22 & 52 &  18 & 410 \\
C02 &  33 & 38 &  13 & 48 & 21 & 16 & 58 & 83 &  49 & 359 \\
C03 &  52 & 28 &  24 & 77 & 51 & 45 & 42 & 63 &  49 & 431 \\
C04 & 103 & 98 &  32 & 46 & 74 & 30 & 27 & 33 &  19 & 462 \\
C05 &  27 &  7 &  47 & 68 & 82 & 74 & 62 & 39 &  48 & 454 \\
C06 &  12 & 53 &  46 & 77 & 57 & 41 & 24 &  9 & 120 & 439 \\
C07 &  35 & 43 & 107 & 60 & 40 & 82 & 80 & 56 &  22 & 525 \\
C08 &  41 & 76 &  99 & 20 & 41 & 69 & 20 & 32 &  38 & 436 \\
C09 &  82 & 32 &  52 & 24 & 29 & 14 & 58 & 51 &  42 & 384 \\
\midrule
\textbf{max} & 103 & 98 & 107 & 77 & 82 & 85 & 80 & 83 & 120 & \textbf{525} \\
\bottomrule
\end{tabular}
\end{table*}

\begin{table*}[h]
\centering
\small
\setlength{\tabcolsep}{6pt}
\renewcommand{\arraystretch}{1.05}
\caption{Per-client round budgets on Split-TinyImageNet ($10$ tasks $\times$
$20$ classes, $N{=}10$ clients, heterogeneity $\mathrm{Dir}(\alpha{=}0.5)$, $E_{\mathrm{loc}}{=}4$, $B{=}64$). Each entry is the number of rounds client $i$
needs for task $\tau_t$. The schedule horizon is the largest client total,
$R=695$ rounds.}
\label{tab:round-budgets-tinyimagenet}
\begin{tabular}{l cccccccccc c}
\toprule
& \multicolumn{10}{c}{\textbf{Task}} & \\
\cmidrule(lr){2-11}
\textbf{Client} & $\tau_0$ & $\tau_1$ & $\tau_2$ & $\tau_3$ & $\tau_4$ & $\tau_5$ & $\tau_6$ & $\tau_7$ & $\tau_8$ & $\tau_9$ & \textbf{Total} \\
\midrule
C00 & 63 & 66 & 67 & 31 &  59 & 56 & 54 & 97 & 50 & 42 & 585 \\
C01 & 80 & 77 & 49 & 68 &  50 & 57 & 78 & 97 & 60 & 79 & 695 \\
C02 & 48 & 82 & 76 & 52 &  64 & 65 & 68 & 78 & 61 & 62 & 656 \\
C03 & 89 & 37 & 46 & 72 &  65 & 69 & 60 & 69 & 94 & 85 & 686 \\
C04 & 81 & 63 & 63 & 96 &  76 & 66 & 37 & 37 & 42 & 67 & 628 \\
C05 & 78 & 47 & 62 & 74 &  44 & 46 & 60 & 54 & 61 & 35 & 561 \\
C06 & 56 & 81 & 72 & 67 &  58 & 64 & 55 & 46 & 80 & 72 & 651 \\
C07 & 56 & 63 & 78 & 70 &  32 & 53 & 53 & 37 & 68 & 77 & 587 \\
C08 & 47 & 70 & 73 & 62 &  78 & 77 & 83 & 47 & 56 & 57 & 650 \\
C09 & 33 & 42 & 45 & 37 & 103 & 76 & 83 & 67 & 58 & 55 & 599 \\
\midrule
\textbf{max} & 89 & 82 & 78 & 96 & 103 & 77 & 83 & 97 & 94 & 85 & \textbf{695} \\
\bottomrule
\end{tabular}
\end{table*}


\end{document}